\documentclass[letterpaper]{article} 
\usepackage{aaai2027}
\usepackage[hyphens]{url}  
\usepackage{graphicx} 
\usepackage{natbib}  
\usepackage{caption} 
\usepackage{algorithm}
\usepackage{algorithmic}

\definecolor{rowgray}{gray}{0.55}

\usepackage{array}

\usepackage{newfloat}
\usepackage{listings}
\DeclareCaptionStyle{ruled}{labelfont=normalfont,labelsep=colon,strut=off} 
\floatstyle{ruled}
\newfloat{listing}{tb}{lst}{}
\floatname{listing}{Listing}

\usepackage{booktabs}

\usepackage{xspace}

\usepackage{standalone}
\usepackage{subfiles}
\usepackage{tabularx}

\makeatletter
\DeclareRobustCommand\onedot{\futurelet\@let@token\@onedot}
\def\@onedot{\ifx\@let@token.\else.\null\fi\xspace}

\def\ie{\emph{i.e}\onedot}

\makeatother

\usepackage{enumitem}

\usepackage{amsmath,amsfonts,bm,amsthm}

\def\vbeta{{\bm{\beta}}}
\def\vgamma{{\bm{\gamma}}}
\newcommand{\vepsilon}{\boldsymbol{\epsilon}}

\def\eqref#1{equation~\ref{#1}}

\def\1{\bm{1}}

\def\vh{{\bm{h}}}

\def\vp{{\bm{p}}}

\def\vu{{\bm{u}}}
\def\vv{{\bm{v}}}

\def\vx{{\bm{x}}}

\def\vz{{\bm{z}}}

\DeclareMathAlphabet{\mathsfit}{\encodingdefault}{\sfdefault}{m}{sl}
\SetMathAlphabet{\mathsfit}{bold}{\encodingdefault}{\sfdefault}{bx}{n}
\newcommand{\tens}[1]{\bm{\mathsfit{#1}}}

\def\tD{{\tens{D}}}
\def\tE{{\tens{E}}}
\def\tF{{\tens{F}}}
\def\tG{{\tens{G}}}
\def\tH{{\tens{H}}}

\def\tL{{\tens{L}}}
\def\tM{{\tens{M}}}

\def\tR{{\tens{R}}}
\def\tS{{\tens{S}}}

\def\tU{{\tens{U}}}
\def\tV{{\tens{V}}}

\def\tZ{{\tens{Z}}}

\newcommand{\R}{\mathbb{R}}

\newcommand{\qualimg}[1]{%
    \IfFileExists{#1}{%
        \includegraphics[width=0.136\textwidth]{#1}%
    }{%
        \fbox{%
            \parbox[c][0.095\textwidth][c]{0.125\textwidth}{%
                \centering
                \scriptsize Missing image
            }%
        }%
    }%
}

\title{Motion Prior Conditioning for Visual Trajectory Forecasting}

\author {
    Jingxi Zhang\textsuperscript{\rm 1}\equalcontrib,
    Lei Wang\textsuperscript{\rm 1}\equalcontrib,
    Yongsheng Gao\textsuperscript{\rm 1}\thanks{Corresponding author.},
    Jun Zhou\textsuperscript{\rm 2}
}
\affiliations {
    \textsuperscript{\rm 1}Griffith University\\ \textsuperscript{\rm 2}East China Normal University\\
    
    \{jingxi.zhang, l.wang4, yongsheng.gao\}@griffith.edu.au, jzhou@ee.ecnu.edu.cn
}

\begin{document}

\maketitle

\begin{abstract}
Sparse trajectory forecasting provides an efficient way to predict future visual dynamics without generating every future pixel. However, existing approaches primarily reason from appearance features and observed point motion, requiring the forecasting model to implicitly determine which local motion evidence is relevant to each point's future. This can place a substantial learning burden on the model, particularly when training data are limited. We introduce Motion Prior Conditioning (MPC), a motion-aware framework for data-efficient trajectory forecasting. Our key insight is that before predicting where a point will move next, the model should explicitly consider how motion-relevant its current spatial context is. To this end, MPC learns a spatially varying motion prior from visual context and observed motion. At each point location, the prior is queried to obtain a point-specific motion relevance signal, which adaptively conditions the point's visual and motion representations before autoregressive future-motion prediction. Unlike approaches that treat motion solely as an input or prediction target, MPC uses motion relevance as a conditioning prior, allowing the forecasting model to selectively adapt how local evidence is represented while preserving the original trajectory prediction objective and output space. We train MPC on only 0.04M video clips and evaluate it on OWM, PhysicsIQ, and Physion, spanning diverse open-set dynamics and structured physical interactions. Under identical training data and forecasting backbones, MPC improves the matched baseline, reducing trajectory error from 0.042 to 0.037 on OWM, 0.104 to 0.102 on PhysicsIQ, and 0.053 to 0.045 on Physion. These results demonstrate that explicitly modeling motion relevance as a conditioning prior provides an effective inductive bias for data-efficient future trajectory forecasting.
\end{abstract}

\begin{links}
    \link{Code}{https://github.com/Zhang-vu/MPC-forecasting}
\end{links}

\section{Introduction}

Understanding how a visual scene may evolve into the future is a fundamental
capability for intelligent systems~\cite{villarplayslot}. Rather than generating future videos at
the pixel level, recent methods~\cite{pallotta2025syncvp,boduljak2025happens,yang2025tra} represent future dynamics through the
trajectories of a sparse set of points. Such trajectory
representations provide a compact description of scene evolution, capturing
object motion and physical interactions 
while avoiding much of the
computational cost and visual redundancy of full-frame generation. This makes
sparse trajectory forecasting a promising formulation for reasoning about
diverse and open-set visual dynamics.

\begin{figure}[tbp]
    \centering
    \includegraphics[width=\columnwidth]{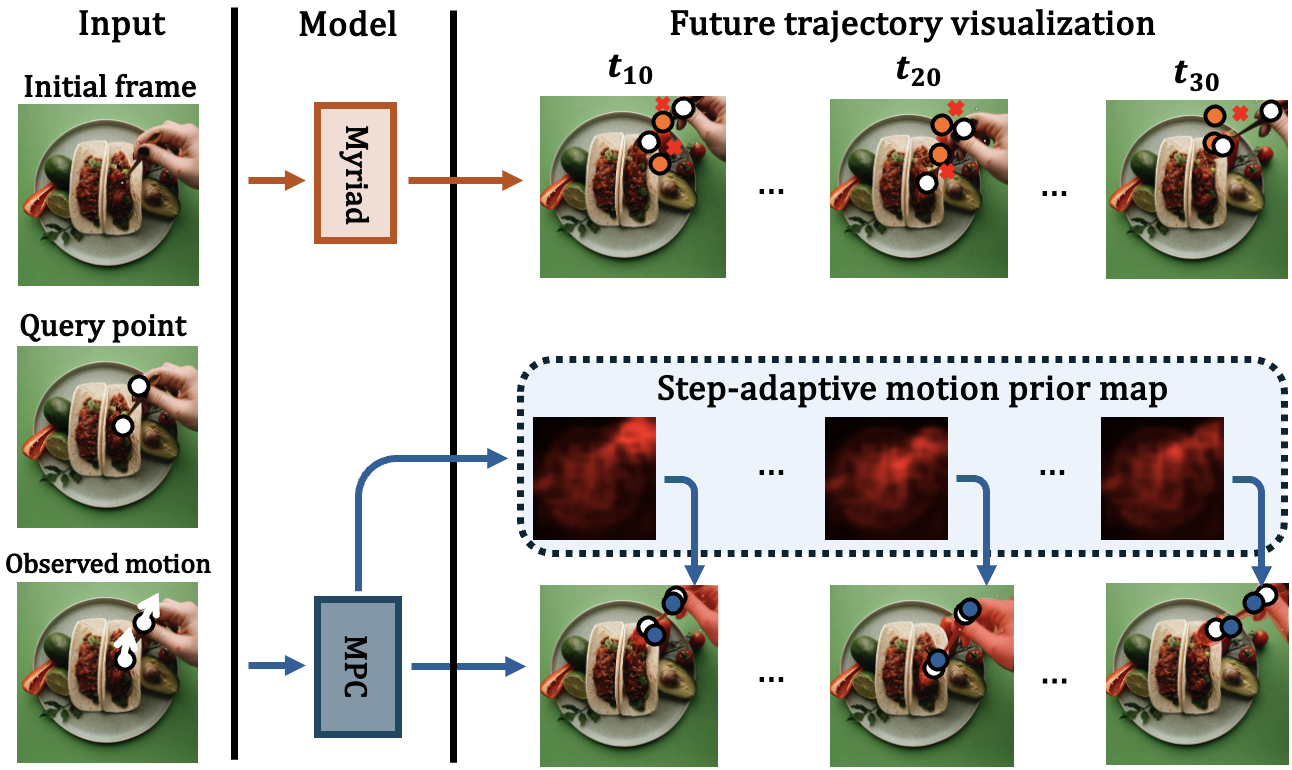}
    \caption{
Motivation for Motion Prior Conditioning (MPC).
Myriad forecasts trajectories without explicitly modeling where motion is
relevant, which can lead to trajectory drift. MPC instead learns a
step-adaptive spatial motion prior and queries it along each evolving
trajectory to condition point representations for more reliable forecasting.
White dots denote observed points in the input and ground-truth locations in
future frames; red crosses highlight prediction drift.
}
        \label{fig:qualitative_motion_prior}
\end{figure}

Despite recent progress, accurate future trajectory forecasting remains
challenging. Existing approaches~\cite{lu2026generative,thakkar2026forecasting} primarily reason from visual
appearance and observed point motion: appearance describes the scene and its
contents, while observed trajectories provide direct evidence of how points
have moved. However, these cues do not explicitly indicate \emph{where motion
evidence is relevant to future prediction}. Consequently, the forecasting
model should learn how motion evolves and implicitly determine
which spatial motion context should influence each point. This entanglement
can make learning difficult, particularly when only limited training data are
available.

We argue that \emph{motion relevance should be modeled explicitly as a prior
for trajectory forecasting}. Our key insight is simple: before predicting
where a point will move next, the model should consider how motion-relevant
its current spatial context is. Such a prior should not directly prescribe
future displacement. Instead, it should act as complementary context that
guides how appearance and observed dynamics are represented for prediction.
This separates two related questions: \emph{where is motion evidence relevant?}
and \emph{given the available evidence, where will the point move next?}

Motivated by this insight, we introduce Motion Prior Conditioning
(MPC), a motion-aware framework that explicitly incorporates spatial motion
relevance into trajectory representations. As illustrated in
Fig. \ref{fig:qualitative_motion_prior}, MPC estimates a spatially varying motion prior by
combining visual context with observed point motion. Each trajectory
dynamically queries this prior at its current location, converting the shared
spatial prior into a point-specific motion relevance signal. MPC then uses
this signal to condition both the visual and motion representations of the
point before future-motion prediction. As the predicted trajectory evolves,
its changing location leads to correspondingly adaptive motion-aware
conditioning throughout autoregressive forecasting.
Crucially, MPC uses the motion prior to \emph{condition representations},
rather than to directly predict or modify future displacement. The trajectory
forecaster therefore retains the original prediction objective and output
space, while gaining an explicit inductive bias about spatial motion
relevance. This design also provides a natural advantage when training data
are limited: instead of requiring the forecasting backbone to discover motion
relevance entirely through implicit representation learning, MPC explicitly
structures this information and makes it available to each trajectory at the
location where it is needed.

We evaluate MPC on OWM, PhysicsIQ, and Physion, covering diverse open-set
dynamics and structured physical interactions. Using only approximately
0.04M training clips, MPC consistently improves over a matched forecasting
baseline trained with identical data and the same backbone. Specifically,
MPC reduces Best-5 trajectory error from 0.042 to 0.037 on OWM, from
0.104 to 0.102 on PhysicsIQ, and from 0.053 to 0.045 on Physion.
These improvements across complementary benchmarks demonstrate the benefit
of explicitly incorporating spatial motion relevance into trajectory
forecasting, particularly under limited training data.

Our main \textbf{contributions} are:
\renewcommand{\labelenumi}{\roman{enumi}.}
\begin{enumerate}[leftmargin=0.5cm]
    \item We introduce Motion Prior Conditioning (MPC), a new
    formulation that explicitly models spatial motion relevance as a
    conditioning prior for future trajectory forecasting, rather than leaving
    motion relevance to be learned entirely implicitly.

    \item We develop a location-aware prior conditioning mechanism
    that estimates a spatial motion prior from visual context and observed
    motion, dynamically queries it at each trajectory's current location, and
    uses the resulting point-specific relevance to condition visual and motion
    representations before future-motion prediction.

    \item We demonstrate consistent improvements on OWM, PhysicsIQ, and
    Physion using only approximately $0.04$M training clips, including
    controlled gains over the same forecasting backbone trained with identical
    data, showing the effectiveness of explicit motion-prior conditioning for
    learning future visual dynamics from limited data.
\end{enumerate}

\begin{figure*}[tbp]
    \centering
    \includegraphics[width=0.75\linewidth]{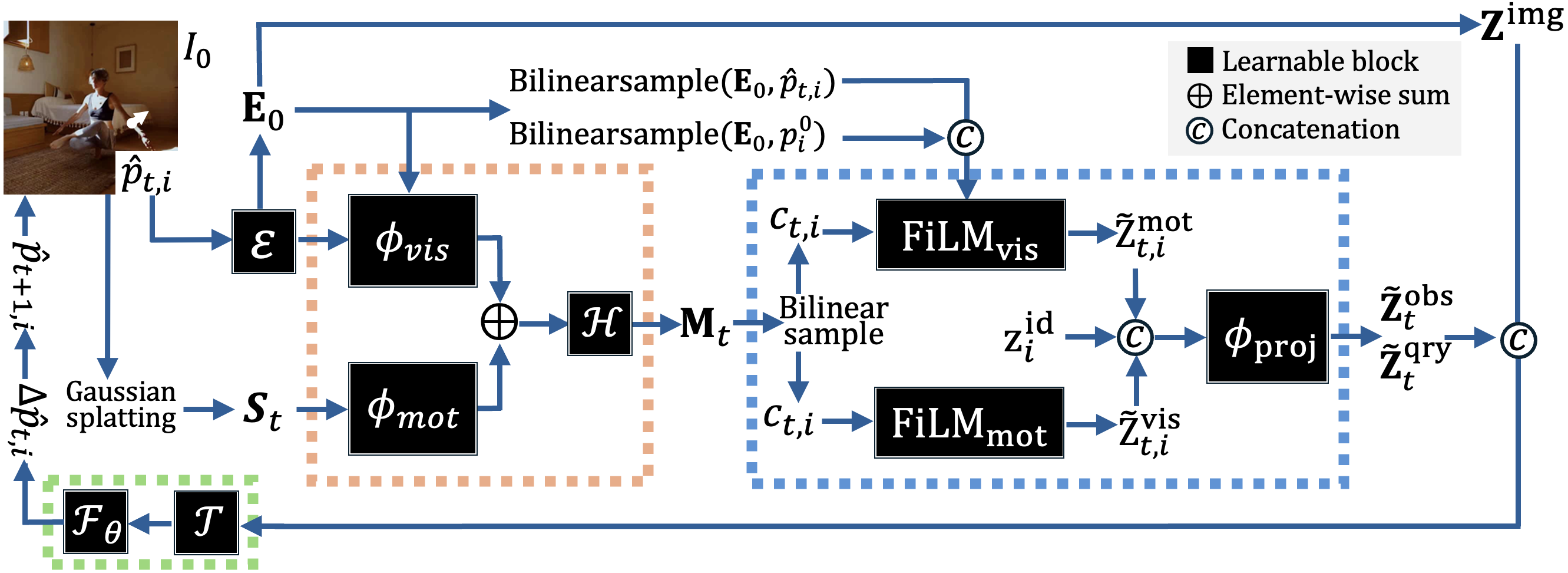}
    \caption{Overview of MPC.
MPC comprises three components:
\emph{motion prior estimation} (orange) learns a step-adaptive spatial prior
$\tM_t$ from visual context and observed motion;
\emph{pointwise motion prior conditioning} (blue) queries the prior at each
predicted point location to obtain relevance $c_{t,i}$, which modulates visual
and motion representations via Vector FiLM; and
\emph{motion-aware trajectory forecasting} (green) uses the conditioned point
tokens and visual tokens to predict the next displacement
$\Delta\hat{\vp}_{t,i}$. The updated trajectory is fed back to re-estimate the
prior, enabling motion relevance to adapt throughout autoregressive forecasting.}
    \label{fig:main_pipeline}
\end{figure*}

\section{Related Work}

\noindent\textbf{Future dynamics and trajectory forecasting.}
Future visual prediction has traditionally been formulated through dense
pixel- or latent-space generation~\cite{ho2022video,zhang2024extdm,yu2023magvit,lu2024vdt}, which jointly models appearance
and dynamics but can be computationally expensive when sampling multiple
plausible futures. Advances in long-term point tracking, 
including
TAPIR~\cite{doersch2023tapir}, CoTracker~\cite{karaev2024cotracker}, and BootsTAPIR~\cite{doersch2024bootstap}, have enabled
point trajectories to serve as a compact alternative for representing scene
dynamics. Beyond tracking observed videos, trajectory representations have
increasingly been used for dynamics modeling and future prediction.
DOMA~\cite{zhang2024degrees} infers continuous motion fields from observed trajectories,
while recent forecasting approaches 
model multimodal futures using
generative objectives such as diffusion~\cite{bae2024singulartrajectory} and flow matching~\cite{fu2025moflow}. MoMaps \cite{lei2025momaps} learns pixel-aligned spatial motion priors for future motion generation. Most closely
related to our setting, Myriad~\cite{baumann2026envisioning} formulates open-set future prediction
as autoregressive sparse trajectory generation, while Forecasting Motion in
the Wild~\cite{thakkar2026forecasting} models category-agnostic future dynamics through dense
point trajectories and a diffusion transformer. These approaches primarily
focus on how future trajectories are represented and generated. In contrast,
MPC addresses a complementary question: \emph{how should spatial motion
relevance be incorporated into point representations before future motion is
predicted?} MPC explicitly estimates such relevance as a spatial prior,
queries it according to each point's evolving location, and uses it to
condition trajectory representations while retaining the original trajectory
prediction space.

\noindent\textbf{Motion representations and motion-aware learning.}
Explicit motion representations, including optical flow~\cite{huang2022flowformer,wang2024sea}, temporal
differences~\cite{huang2023mgmae}, motion fields~\cite{prokudin2023dynamic,wang2023nemo}, and point trajectories~\cite{doersch2023tapir,karaev2024cotracker,zholus2025tapnext,lu2026generative}, have long complemented
appearance features in video understanding~\cite{fan2023motion,zhao2025efficient}. Recent methods~\cite{he2024decoupling} further
highlight the benefit of explicitly separating or combining motion and
appearance cues~\cite{zhang2023extracting,gonzalez2025videospats}. Taylor Videos~\cite{wang2024taylor} exploits temporal differences to
emphasize motion-centric information for video recognition, while Segment Any
Motion~\cite{huang2025segment} combines long-range trajectories with semantic visual
features to identify moving objects. Related approaches infer dense or
continuous motion fields from sparse trajectories~\cite{zhang2024degrees}, demonstrating
that sparse observations can provide useful spatial structure beyond the
observed points. MPC builds on this broader principle but uses motion for a
different purpose: rather than treating it as an additional recognition
modality or directly estimating future motion from a dense field, we learn
\emph{motion relevance} as a spatial conditioning prior. The resulting
point-specific relevance modulates visual and motion representations before
trajectory prediction, without directly prescribing the future displacement.

\noindent\textbf{Motion conditioning for visual generation.}
Motion has also become an important conditioning signal for controllable video
and dynamic-scene generation. 
Motion Prompting~\cite{geng2025motion} conditions video
generation on sparse or dense motion trajectories, Tora~\cite{zhang2025tora} encodes
trajectory controls into hierarchical spatiotemporal representations, and
Through-The-Mask~\cite{yariv2025through} and PoseTraj~\cite{ji2025posetraj} introduce structured
motion controls for video generation. Track4Gen~\cite{jeong2025track4gen} further incorporates
point-tracking supervision into video diffusion representations to improve
spatiotemporal consistency, while tracking-guided 4D generation
methods~\cite{sun2026tracking,cai2024generative} use trajectory-derived information to guide dynamic scene
generation. Although these works show the effectiveness of explicit
motion conditioning, their motion signals typically specify, supervise, or
control the dynamics to be generated. Our problem is different: in future
trajectory forecasting, the future motion is itself unknown. MPC therefore
does not condition on prescribed future trajectories; it infers a motion prior
from the available visual context and observed motion and uses the prior to
adapt each point's representation before its future displacement is predicted.

\section{Method}


\noindent\textbf{Overview.} We introduce MPC, a motion-aware framework that
explicitly incorporates spatial motion relevance into trajectory forecasting.
As illustrated in Fig.~\ref{fig:qualitative_motion_prior}, MPC estimates a spatially varying motion
prior from the initial visual observation and the currently available
point-motion state. At each forecasting step, every query point samples this
prior at its current predicted location to obtain a point-specific motion
relevance signal, which conditions its visual and motion representations
before the next displacement is predicted.

A key property of MPC is that motion relevance adapts jointly with trajectory
evolution. As the predicted trajectories evolve, their updated motion states
are used to re-estimate the spatial prior, while their updated locations
determine where the prior is queried. MPC therefore captures both the evolving
scene-level distribution of motion relevance and the location-specific
relevance experienced by each trajectory. The conditioned representations are
then used for the next displacement prediction, and the process repeats
autoregressively.

This creates a recurrent coupling between future trajectory prediction and
motion relevance: the evolving trajectory updates where motion is relevant,
and the resulting motion relevance in turn conditions how the trajectory is
represented for its next prediction. Unlike directly predicting or imposing
future motion, 
MPC uses motion relevance as an adaptive conditioning prior,
introducing explicit motion awareness into the forecasting representation
while preserving the original trajectory prediction objective and output
space.

\subsection{Motion Prior Estimation}
\label{sec:motion_prior}

Sparse point trajectories provide direct evidence of scene dynamics, but only
at a limited set of spatial locations. Visual features provide dense scene
context, but do not explicitly indicate where motion is relevant. MPC combines
these complementary cues to estimate a spatially varying \emph{motion prior}
at each forecasting step (Fig.~\ref{fig:main_pipeline}, orange dashed box). The prior provides a dense, scene-aware representation
of motion relevance from the currently available trajectory state.

\noindent\textbf{Spatial motion encoding.}
At forecasting step $t$, let $\vp_{t,i}\in\R^2$ and
$\Delta\vp_{t,i}=(\Delta x_{t,i},\Delta y_{t,i})$ denote the current location
and displacement of point $i$, respectively. We first rasterize the available
sparse motion observations onto an $H_f\times W_f$ spatial grid using Gaussian
splatting. For grid location $\vu$, the spatial affinity to point $i$ is
    $w_{t,i}(\vu)
    =
    \exp\left(
        -\frac{\|\vu-\vp_{t,i}\|_2^2}{2\sigma^2}
    \right)$,
where $\sigma$ controls the spatial extent of each observation. To reduce the influence of nearly static points, we further weight each
observation according to its displacement magnitude:
\begin{equation}
    \!\!\!\!\!\!\!\!\alpha_{t,i}
    \!=\!
    \operatorname{clip}
    \left(
        \frac{\|\Delta\vp_{t,i}\|_2}{\tau_m},\,0,\,1
    \right),
    \quad
    \tilde{w}_{t,i}(\vu)
    \!=\!
    \alpha_{t,i}w_{t,i}(\vu),
    \label{eq:motion_weight}
\end{equation}
where $\operatorname{clip}(x,0,1)\!=\!\min(\max(x,0),1)$ bounds its input to
$[0,1]$, and $\tau_m$ controls the motion scale. Thus, nearly static points
receive small weights, while sufficiently large displacements saturate at
unit weight.

Using these weights, we aggregate the sparse observations into dense spatial
motion statistics:
\begin{equation}
\begin{aligned}
    \!\!\!\!\!\!\tR_t(\vu)
    &\!=\!
    \operatorname{clip}
    \!\left(\!
        \sum_i \!\tilde{w}_{t,i}(\vu),\,0,\,1
    \!\right)\!, \quad \!\!\!\tV_t(\vu)
    \!=\!
    \frac{
        \sum_i \tilde{w}_{t,i}(\vu)\|\Delta\vp_{t,i}\|_2
    }{
        \sum_i \tilde{w}_{t,i}(\vu)+\epsilon
    }, \\
    \!\!\!\!\!\!\!\tF_{t,x}(\vu)
    &\!=\!
    \frac{
        \sum_i \tilde{w}_{t,i}(\vu)\Delta x_{t,i}
    }{
        \sum_i \tilde{w}_{t,i}(\vu)+\epsilon
    }, \quad \!\!\!
    \tF_{t,y}(\vu)
    \!=\!
    \frac{
        \sum_i \tilde{w}_{t,i}(\vu)\Delta y_{t,i}
    }{
        \sum_i \tilde{w}_{t,i}(\vu)+\epsilon
    }.
\end{aligned}
\label{eq:splat_features}
\end{equation}
Here, $\tR_t$ measures the spatial support of observed motion,
$\tF_{t,x}$ and $\tF_{t,y}$ encode the locally weighted horizontal and
vertical displacements, and $\tV_t$ captures the corresponding local motion
magnitude. We use $\epsilon=10^{-6}$ for numerical stability when the local
motion support is close to zero. Together with
normalized coordinate maps $\tU_x$ and $\tU_y$, these statistics form the
six-channel spatial motion condition
\begin{equation}
    \tS_t
    =
    \left[
        \tU_x,\,
        \tU_y,\,
        \tR_t,\,
        \tF_{t,x},\,
        \tF_{t,y},\,
        \tV_t
    \right].
    \label{eq:motion_condition}
\end{equation}
Thus, $\tS_t$ encodes both \emph{where} motion evidence is observed and
\emph{how} nearby points are moving, transforming sparse trajectory dynamics
into a dense spatial representation.

\noindent\textbf{Scene-aware motion prior.}
Motion observations alone provide limited information about the scene regions
to which those dynamics belong. We therefore combine $\tS_t$ with dense visual
context extracted from the initial observation:
\begin{equation}
    \tE_0
    \!=\!
    \mathcal{E}(I_0),
    \quad
    \tE_0\!\in\!\R^{H_f\times W_f\times C_f},
    \label{eq:visual_features}
\end{equation}
where $\mathcal{E}$ denotes the visual encoder and $H_f$, $W_f$, and $C_f$
denote the height, width, and channel dimension of its feature map. We construct $\tS_t$ at the same spatial resolution and independently project
the visual and motion representations into a shared feature space. Their fused
representation is mapped to spatial prior logits:
\begin{equation}
    \tL_t
    \!=\!
    \mathcal{H}
    \left(
        \phi_{\mathrm{vis}}(\tE_0)
        +
        \phi_{\mathrm{mot}}(\tS_t)
    \right),
    \quad
    \tM_t
    \!=\!
    \operatorname{sigmoid}(\tL_t),
    \label{eq:motion_prior_estimation}
\end{equation}
where $\phi_{\mathrm{vis}}$ and $\phi_{\mathrm{mot}}$ are learnable feature
projections, $\mathcal{H}$ is a lightweight spatial prediction network,
$\tL_t\in\mathbb{R}^{H_f\times W_f}$ denotes the motion-prior logits, and
$\tM_t\in[0,1]^{H_f\times W_f}$ is the corresponding spatial motion-prior map.
Thus, $\tM_t$ represents the estimated motion relevance across the scene at
forecasting step $t$.
Unlike a prior computed once and held fixed throughout forecasting, $\tM_t$
is \emph{step-adaptive}: the initial visual context remains fixed, while the
spatial motion condition $\tS_t$ is updated from the currently available
point-motion state. The prior can therefore evolve as forecasting proceeds.
How this shared spatial prior is converted into trajectory-specific
conditioning is described in the next subsection.

\begin{figure}[tbp]
    \centering
    \includegraphics[width=\columnwidth]{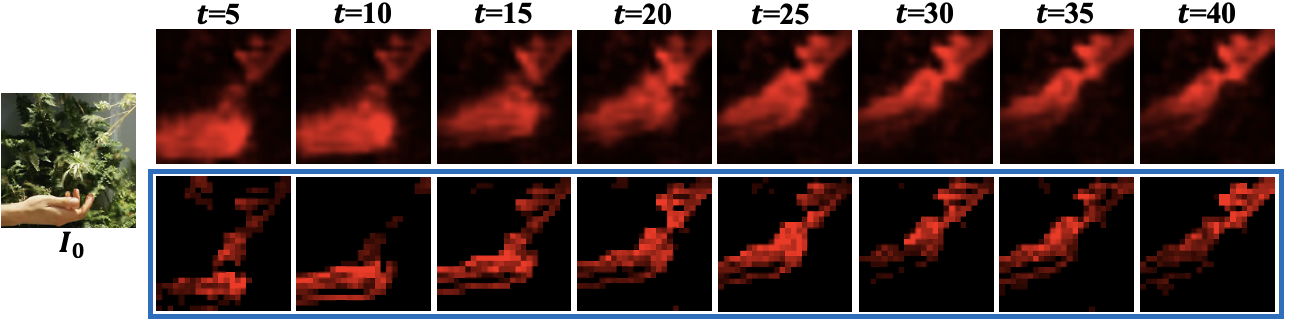}
    \caption{Visualization of the learned motion prior.
Given the initial frame $I_0$, the predicted prior $\tM_t$ (top) evolves
across forecasting steps and captures the spatial motion-relevance patterns
of the temporal-change target $\tM_t^{*}$ (bottom, blue box).
This demonstrates that MPC learns a \emph{step-adaptive spatial prior} that tracks
where motion is relevant, providing dynamic conditioning for trajectory
forecasting.
}
    \label{fig:motion_prior_map_vis}
\end{figure}

\noindent\textbf{Motion prior supervision.}
We supervise the motion-prior estimator with dense temporal-change cues from
the training video (Fig. \ref{fig:motion_prior_map_vis}). Let $G_t$ denote the grayscale representation of frame
$I_t$. For each adjacent frame pair $(I_t,I_{t+1})$, we compute
\begin{equation}
    \tD_t(\vu)
    =
    \frac{
        |G_{t+1}(\vu)-G_t(\vu)|
    }{
        \max_{\vv}|G_{t+1}(\vv)-G_t(\vv)|
        +\epsilon
    },
    \label{eq:temporal_change}
\end{equation}
where $\epsilon$ ensures numerical stability. The normalized map
$\tD_t\in[0,1]$ provides a dense measure of relative temporal appearance
change. For each supervised transition, we resize this map to the spatial
resolution of the predicted prior and use it as the supervision target:
\begin{equation}
    \tM_t^{*}
    =
    \mathcal{R}(\tD_t),
    \qquad
    t\in\mathcal{A}_{\mathrm{sup}},
    \label{eq:dense_prior_target}
\end{equation}
where $\mathcal{R}(\cdot)$ denotes spatial resizing and
$\mathcal{A}_{\mathrm{sup}}$ is the set of adjacent frame pairs used for
supervision. This provides dense supervision for learning motion relevance
without requiring dense motion annotations. Importantly, $I_{t+1}$ is used
only to construct the auxiliary target during training and is never provided
as input to the motion-prior estimator or trajectory forecaster at inference
time.

We optimize the prior with a masked, weighted regression objective. The
spatial weight is defined as
\begin{equation}
    W_t(\vu)
    =
    \mathbb{I}\!\left[\tM_t^{*}(\vu)>0\right]
    \left(
        1+\alpha\tM_t^{*}(\vu)
    \right),
    \label{eq:motion_prior_weight}
\end{equation}
where $\mathbb{I}[\cdot]$ denotes the indicator function, which equals one
when its condition is satisfied and zero otherwise. The indicator restricts
supervision to locations exhibiting temporal change, while $\alpha$ controls
the additional emphasis placed on stronger changes. The
motion-prior loss is
\begin{equation}
    \mathcal{L}_{\mathrm{prior}}
    =
    \frac{
        \sum_{t\in\mathcal{A}_{\mathrm{sup}}}
        \sum_{\vu}
        W_t(\vu)
        \left(
            \tM_t(\vu)-\tM_t^{*}(\vu)
        \right)^2
    }{
        \sum_{t\in\mathcal{A}_{\mathrm{sup}}}
        \sum_{\vu}W_t(\vu)
        +\epsilon
    }.
    \label{eq:motion_prior_loss}
\end{equation}

\subsection{Pointwise Motion Prior Conditioning}
\label{sec:pointwise_conditioning}


The motion prior $\tM_t$ represents motion relevance over the spatial feature
grid, while trajectory forecasting operates on individual points. MPC bridges
these representations by querying the step-adaptive prior at each point's
current predicted location, yielding a point-specific conditioning signal that
evolves with the trajectory (Fig.~\ref{fig:main_pipeline}, blue dashed box).

\noindent\textbf{Pointwise prior querying.} At forecasting step $t$, we bilinearly sample the prior logits $\tL_t$ at the
current predicted location $\hat{\vp}_{t,i}$ of point $i$ and apply a sigmoid:
\begin{equation}
    \!\!\!\!\!\!\!\!\!\!\!\!c_{t,i}
    \!=\!
    \operatorname{sigmoid}
    \left(
        \operatorname{BilinearSample}
        \left(
            \tL_t,
            \hat{\vp}_{t,i}
        \right)
    \right),
    \quad
    c_{t,i}\!\in\![0,1],
    \label{eq:pointwise_prior_query}
\end{equation}
where $c_{t,i}$ denotes the motion relevance associated with the point's
current spatial context. The resulting signal is adaptive in both state and
space: $\tL_t$ changes with the currently available point-motion state, while
the sampling location changes as $\hat{\vp}_{t,i}$ evolves. Thus, even though
all points share the same spatial prior at a given forecasting step, each
trajectory receives relevance specific to its evolving context.

\noindent\textbf{Feature modulation.}
We use $c_{t,i}$ to adapt both the visual and motion representations of point
$i$. For the visual stream, we sample the initial visual feature map $\tE_0$
at the point's current predicted location $\hat{\vp}_{t,i}$ and its initial
location $\vp_i^0$:
\begin{equation}
    \!\!\!\!\!\vz^{\mathrm{vis}}_{t,i}
    \!=\!
    \left[
        \operatorname{BilinearSample}
        (\tE_0,\hat{\vp}_{t,i});
        \operatorname{BilinearSample}
        (\tE_0,\vp_i^0)
    \right].
    \label{eq:point_visual_feature}
\end{equation}
The current-location feature captures the evolving spatial context, while the
initial-location feature provides a stable appearance reference for the same
trajectory.

For the motion stream, available trajectory displacements are mapped to motion
embeddings. When the next displacement of a query point is unknown, its motion
embedding is replaced by a learned query embedding. We denote the resulting
representation uniformly by $\vz^{\mathrm{mot}}_{t,i}$. Conditioning is applied
after query formation, allowing the same point-specific relevance signal to
modulate the motion representation used for subsequent forecasting.

Rather than concatenating $c_{t,i}$ with these features, MPC uses separate
vector-valued FiLM transformations~\cite{perez2018film} to modulate the visual and motion streams:
\begin{align}
    \tilde{\vz}^{\mathrm{vis}}_{t,i}
    &=
    \left(
        \mathbf{1}
        +
        \vgamma^{\mathrm{vis}}(c_{t,i})
    \right)
    \odot
    \vz^{\mathrm{vis}}_{t,i}
    +
    \vbeta^{\mathrm{vis}}(c_{t,i}),
    \nonumber \\
    \tilde{\vz}^{\mathrm{mot}}_{t,i}
    &=
    \left(
        \mathbf{1}
        +
        \vgamma^{\mathrm{mot}}(c_{t,i})
    \right)
    \odot
    \vz^{\mathrm{mot}}_{t,i}
    +
    \vbeta^{\mathrm{mot}}(c_{t,i}),
    \label{eq:motion_conditioning}
\end{align}
where $\vgamma^{(\cdot)}$ and $\vbeta^{(\cdot)}$ are learned functions that
map the scalar relevance $c_{t,i}$ to feature-wise scale and shift parameters,
and $\odot$ denotes element-wise multiplication. The residual parameterization
preserves the original feature scale when the learned modulation vanishes,
while separate transformations allow the prior to influence visual context
and motion information differently.

\noindent\textbf{Point token representation.}
The conditioned visual and motion features are combined with the trajectory
identity embedding $\vz_i^{\mathrm{id}}$ and projected into a motion-aware
point token:
\begin{equation}
    \tilde{\vz}_{t,i}
    =
    \phi_{\mathrm{proj}}
    \left(
        \left[
            \tilde{\vz}^{\mathrm{mot}}_{t,i};
            \tilde{\vz}^{\mathrm{vis}}_{t,i};
            \vz_i^{\mathrm{id}}
        \right]
    \right),
    \label{eq:motion_aware_token}
\end{equation}
where $\phi_{\mathrm{proj}}$ denotes the point-token projection. Crucially,
the motion prior does not determine or directly modify the future displacement.
Instead, MPC uses location-dependent motion relevance to adapt how visual and
motion evidence is represented before trajectory forecasting. This preserves
the original prediction space while introducing an explicit motion-aware
inductive bias at the representation level.

\subsection{Motion-Aware Trajectory Forecasting}
\label{sec:trajectory_forecasting}

Given motion-aware point representations, 
we forecast future trajectories autoregressively in the original displacement space (Fig.~\ref{fig:main_pipeline}, green dashed box). The visual feature map
$\tE_0$ is flattened and projected into global visual tokens
$\tZ^{\mathrm{img}}$ that provide scene-level context. At forecasting step
$t$, these tokens are combined with the motion-aware representations of the
available trajectory states and the current query points:
\begin{equation}
    \tZ_t
    =
    \left[
        \tZ^{\mathrm{img}};
        \tilde{\tZ}^{\mathrm{obs}}_t;
        \tilde{\tZ}^{\mathrm{qry}}_t
    \right],
    \label{eq:forecasting_sequence}
\end{equation}
where $\tilde{\tZ}^{\mathrm{obs}}_t$ and
$\tilde{\tZ}^{\mathrm{qry}}_t$ contain the prior-conditioned point
representations defined in Eq.~(\ref{eq:motion_aware_token}). A causal
attention mask prevents access to subsequent trajectory states, and the
resulting sequence is processed by an autoregressive transformer
$\mathcal{T}$:
    $\tH_t
    =
    \mathcal{T}(\tZ_t)$.
For each point $i$, we extract the corresponding query hidden state
$\vh^{\mathrm{qry}}_{t,i}$ from $\tH_t$, which provides the motion-aware
context for predicting its next displacement.

\noindent\textbf{Stochastic displacement prediction.}
Future motion can be multimodal even under the same observed context. We
therefore model the conditional distribution of the next displacement using
rectified flow~\cite{liu2022flow,lipman2022flow}. Let $\Delta\vp_{t,i}$ be the ground-truth displacement and
$\vepsilon\!\sim\!\mathcal{N}(\mathbf{0},\mathbf{I})$. For
$\tau\!\sim\!\mathcal{U}(0,1)$, we define the linear probability path
    $\vx_{\tau}
    \!=\!
    (1\!-\!\tau)\Delta\vp_{t,i}
    \!+\!
    \tau\vepsilon$,
with target velocity
    $\vu^{*}
    \!=\!
    \vepsilon\!-\!\Delta\vp_{t,i}$.
A conditional velocity network $\mathcal{F}_{\theta}$ predicts the velocity
field from the intermediate displacement state, flow time, and motion-aware
query representation:
    $\hat{\vu}_{\theta}
   \!=\!
    \mathcal{F}_{\theta}
    \left(
        \vx_{\tau},
        \tau;
        \vh^{\mathrm{qry}}_{t,i}
    \right)$.
The flow-matching objective is
\begin{equation}
    \mathcal{L}_{\mathrm{flow}}
    =
    \mathbb{E}_{t,i,\tau,\vepsilon}
    \left[
        \left\|
            \hat{\vu}_{\theta}
            -
            \vu^{*}
        \right\|_2^2
    \right].
    \label{eq:flow_loss}
\end{equation}
Thus, the displacement distribution is learned conditionally on the
motion-aware trajectory representation, while the prediction target itself
remains the original point displacement.

At inference, we initialize
$\vx_1\sim\mathcal{N}(\mathbf{0},\mathbf{I})$ and integrate the learned
velocity field from $\tau=1$ to $\tau=0$:
    $\frac{d\vx_{\tau}}{d\tau}
    =
    \mathcal{F}_{\theta}
    \left(
        \vx_{\tau},
        \tau;
        \vh^{\mathrm{qry}}_{t,i}
    \right)$,
yielding $\Delta\hat{\vp}_{t,i}=\vx_0$. The predicted displacement updates
the trajectory as
    $\hat{\vp}_{t+1,i}
    =
    \hat{\vp}_{t,i}
    +
    \Delta\hat{\vp}_{t,i}$.

\noindent\textbf{Autoregressive motion-aware rollout.}
The updated trajectory state is used to construct the spatial motion condition
$\tS_{t+1}$ for the next forecasting step, from which MPC estimates the
step-adaptive prior $\tM_{t+1}$. The new prior is then queried at
$\hat{\vp}_{t+1,i}$ and used to condition the next point representation before
another displacement is predicted. The overall forecasting process can
therefore be summarized as
\begin{equation}
    \left(\hat{\vp}_{t,i},\,\tS_t\right)
    \rightarrow
    \tM_t
    \rightarrow
    c_{t,i}
    \rightarrow
    \tilde{\vz}_{t,i}
    \rightarrow
    \Delta\hat{\vp}_{t,i}
    \rightarrow
    \hat{\vp}_{t+1,i}.
    \label{eq:mpc_forecasting_loop}
\end{equation}
This recurrent interaction is central to MPC: the evolving trajectory changes
the available motion state and spatial query location, which in turn changes
the motion relevance used to condition subsequent predictions. During
training, future query displacements are learned under teacher forcing with
causal masking; at inference, predicted displacements are recursively fed
back to generate the future trajectory.

\noindent\textbf{Training objective.}
We jointly optimize stochastic trajectory forecasting and motion-prior
estimation:
\begin{equation}
    \mathcal{L}
    =
    \mathcal{L}_{\mathrm{flow}}
    +
    \lambda_{\mathrm{prior}}
    \mathcal{L}_{\mathrm{prior}},
    \label{eq:overall_objective}
\end{equation}
where $\mathcal{L}_{\mathrm{prior}}$ is defined in
Eq.~(\ref{eq:motion_prior_loss}) and $\lambda_{\mathrm{prior}}$ controls its
contribution. The flow objective learns the conditional distribution of future
point displacements, while the auxiliary prior objective encourages the
step-adaptive spatial prior to capture motion relevance useful for pointwise
conditioning.

\begin{figure*}[tbp]
    \centering

    \setlength{\tabcolsep}{0pt}
    \renewcommand{\arraystretch}{1.0}

    \begin{tabular}{
        @{}
        *{10}{>{\centering\arraybackslash}p{0.1\textwidth}}
        @{}
    }
        \textbf{Input} &
        \textbf{SVD} &
        \textbf{CogVideoX} &
        \textbf{SkyReels} &
        \textbf{MAGI-1} &
        \textbf{WAN 2.2} &
        \textbf{Myriad} &
        \textbf{Myriad$\dagger$} &
        \textbf{Ours} &
        \textbf{GT}
        \\

        \multicolumn{10}{@{}c@{}}{%
            \includegraphics[
                width=\textwidth
            ]{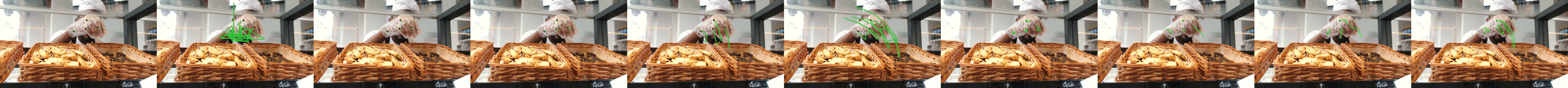}%
        }
        \\

        \multicolumn{10}{@{}c@{}}{%
            \includegraphics[
                width=\textwidth
            ]{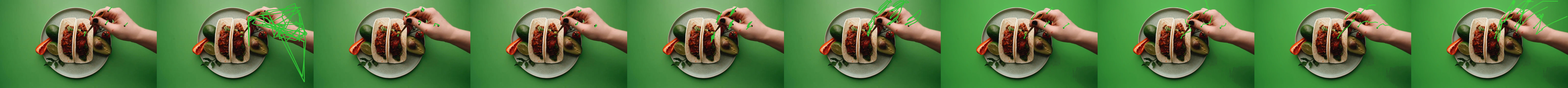}%
        }

        \\

        \multicolumn{10}{@{}c@{}}{%
            \includegraphics[
                width=\textwidth
            ]{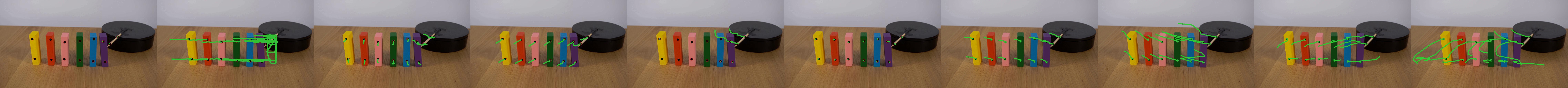}%
        }
        \\

        \multicolumn{10}{@{}c@{}}{%
            \includegraphics[
                width=\textwidth
            ]{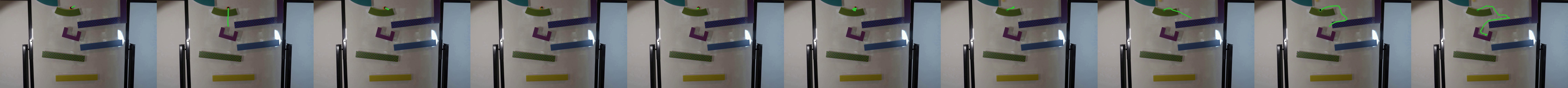}%
        }
        \\

        \multicolumn{10}{@{}c@{}}{%
            \includegraphics[
                width=\textwidth
            ]{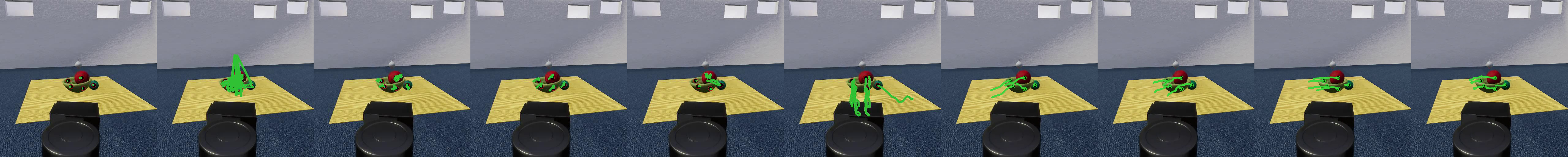}%
        }
        \\

        \multicolumn{10}{@{}c@{}}{%
            \includegraphics[
                width=\textwidth
            ]{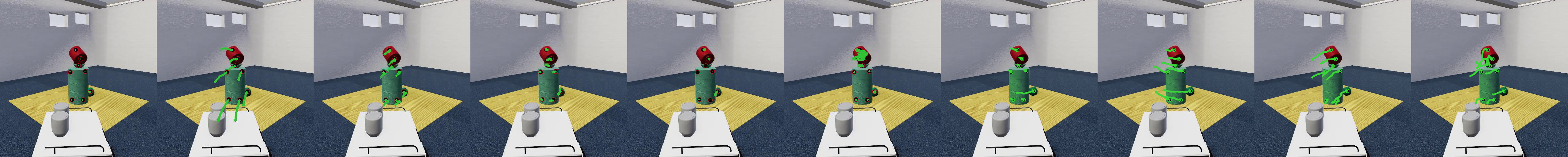}%
        }



    \end{tabular}
    \caption{Qualitative comparison.
Green curves show predicted point trajectories, with ground truth (GT) in the last column. MPC produces trajectories that more closely follow object motion
and ground truth, with less drift and spurious motion than competing methods,
highlighting the benefit of motion-prior conditioning for spatially coherent
trajectory forecasting.
}
    \label{fig:qualitative}
\end{figure*}

\section{Experiment}

\subsection{Experimental Setup}

\noindent\textbf{Datasets.}
We train all models on 38,780 Internet video clips, with pseudo-ground-truth
point trajectories extracted using TAPNext~\cite{zholus2025tapnext}. Each training sample
contains 16 point trajectories over 16 consecutive frames. We evaluate on
three complementary benchmarks: OWM~\cite{baumann2026envisioning}, containing 95 open-set videos with
diverse real-world dynamics; Physion~\cite{bear2021physion}, containing 132 videos of structured
physical interactions; and PhysicsIQ~\cite{motamed2026generative}, containing 97 videos covering diverse
physical dynamics and object interactions. 
Additional dataset and preprocessing details are provided in the
Appendix.

\noindent\textbf{Baselines.}
We compare MPC with Myriad~\cite{baumann2026envisioning}, a sparse trajectory forecasting
method closely related to our prediction setting, and with representative
video-generation models, including MAGI-1~\cite{teng2025magi}, Wan2.2~\cite{wang2025wan},
CogVideo-X~\cite{yang2025cogvideox}, SkyReels V2~\cite{chen2025skyreels}, and SVD 1.1~\cite{blattmann2023stable}.
To isolate the benefit of motion-prior conditioning under the same data
regime, we additionally retrain Myriad on our 0.04M-video training set using
the same forecasting backbone and optimization protocol as MPC. This provides
a direct comparison between conventional trajectory forecasting and our MPC,
while the video-generation baselines
provide a broader comparison with alternative approaches to modeling future
visual dynamics.

\noindent\textbf{Evaluation.}
Following the benchmark protocols, we evaluate all methods using the same
query points and prediction horizons. We generate five stochastic futures
per sample and report Best-5 trajectory MSE, \ie, the minimum trajectory
error among the five predictions, together with Best-5Min following the
official benchmark evaluation~\cite{baumann2026envisioning}. Lower values indicate better performance.

\noindent\textbf{Implementation.}
MPC uses DINOv3~\cite{simeoni2025dinov3} as the visual encoder and an autoregressive
transformer with a rectified-flow displacement head. Unless otherwise stated,
we use the full MPC configuration.
All models are trained
under identical optimization settings for controlled comparison. Full
architecture, optimization, inference, and evaluation details are provided
in the Appendix.
We next compare MPC with existing approaches, followed
by ablations that isolate the contribution of each MPC component.

\begin{table*}[tbp]
\centering
\resizebox{\linewidth}{!}{\begin{tabular}{lccc|cc|cc|cc}
\hline
Method
& Params
& GPU
& Throughput
& \multicolumn{2}{c|}{OWM}
& \multicolumn{2}{c|}{PhysicsIQ}
& \multicolumn{2}{c}{Physion}
\\
& & & (samples/min)$\uparrow$
& Best-5$\downarrow$ & Best-5Min$\downarrow$
& Best-5$\downarrow$ & Best-5Min$\downarrow$
& Best-5$\downarrow$ & Best-5Min$\downarrow$
\\
\hline
SVD 1.1~\cite{blattmann2023stable}
& 1.5B & H200 & 0.714
& 0.054 & 0.119
& 0.138 & 0.241
& 0.070 & 0.147
\\
SkyReels V2~\cite{chen2025skyreels}
& 1.3B & H200 & 0.304
& 0.058 & 0.068
& 0.128 & 0.137
& 0.069 & 0.084
\\
MAGI-1~\cite{teng2025magi}
& 4.5B & H200 & 0.303
& 0.037 & 0.066
& 0.126 & 0.169
& 0.061 & 0.081
\\
Wan2.2~\cite{wang2025wan}
& 14B & H200 & 0.141
& 0.039 & --
& 0.116 & --
& 0.069 & --
\\
CogVideo-X 1.5~\cite{yang2025cogvideox}
& 5B & H200 & 0.051
& 0.051 & --
& 0.100 & --
& 0.063 & --
\\
\color{rowgray}Myriad~\cite{baumann2026envisioning}
& \color{rowgray}665M & \color{rowgray}H200 & \color{rowgray}2200
& \color{rowgray}0.029 & \color{rowgray}0.013
& \color{rowgray}0.115 & \color{rowgray}0.045
& \color{rowgray}0.048 & \color{rowgray}0.020
\\
Myriad$\dagger$~\cite{baumann2026envisioning}
& 665M & V100 & 155
& 0.042 & 0.028
& 0.104 & 0.075
& 0.053 & 0.038
\\
\textbf{MPC (Ours)}
& 674.8M & V100 & 147
& \textbf{0.037} & \textbf{0.025}
& \textbf{0.102} & \textbf{0.073}
& \textbf{0.045} & \textbf{0.031}
\\
\hline

\end{tabular}}
\caption{
Quantitative comparison. 
Best-5 and Best-5Min report trajectory error ($\downarrow$), and throughput
is measured in samples per minute ($\uparrow$).
The original Myriad is trained on 10M open-set Internet videos, whereas
Myriad$\dagger$ is retrained on the same 0.04M-video training set as MPC,
providing a controlled comparison under the same data regime.
MPC consistently reduces trajectory error over Myriad$\dagger$ across all
three benchmarks with modest additional parameters and inference cost.
}
\label{tab:open_set_motion_comparison}
\end{table*}

\begin{figure*}[tbp]
    \centering
    \includegraphics[width=\textwidth]{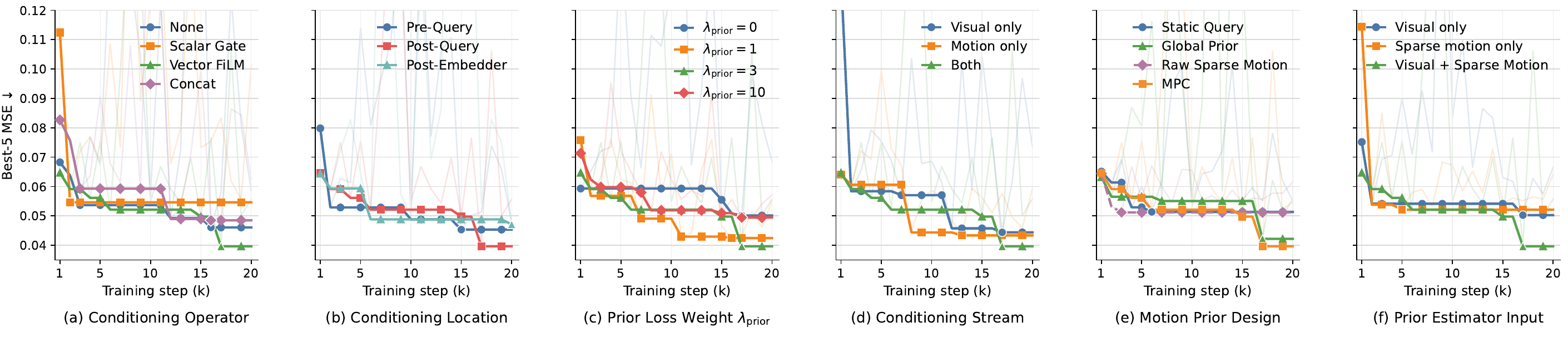}
    \caption{
Ablation studies of key MPC design choices on OWM-95.
Solid curves show the best-so-far Best-5 MSE, while faint curves show
raw checkpoint results from 1K to 20K training steps. Lower is better.
}
    \label{fig:ablation_study}
\end{figure*}

\subsection{Comparison to State of the Art}
\label{sec:sota_comparison}

\noindent\textbf{Quantitative results.}
Table~\ref{tab:open_set_motion_comparison} compares MPC with trajectory
forecasting and representative video-generation methods. The controlled comparison with Myriad$\dagger$ isolates the
contribution of MPC, since both models use the same 0.04M training videos, forecasting backbone, and V100 evaluation protocol. MPC consistently improves
both metrics across all three benchmarks: Best-5 decreases from 0.042 to 0.037
on OWM, 0.104 to 0.102 on PhysicsIQ, and 0.053 to 0.045 on Physion, while
Best-5Min decreases from 0.028/0.075/0.038 to 0.025/0.073/0.031. 
These controlled gains support our central premise:
explicitly modeling \emph{where motion is relevant} and using it to condition
point representations provides a useful inductive bias beyond appearance and
observed motion alone.
The original Myriad, trained on 10M videos, remains stronger on OWM and
Physion, while MPC achieves lower Best-5 on PhysicsIQ (0.102 vs.\ 0.115).
Notably, MPC uses only 0.04M training videos, or approximately $250\times$
fewer videos. The comparison therefore highlights the data efficiency of
motion-prior conditioning: with substantially less training data, MPC improves
the matched Myriad$\dagger$ baseline and remains competitive with the
large-scale Myriad model across diverse dynamics.
MPC is also competitive with larger video-generation models
(1.3B--14B parameters), matching the best Best-5 result on OWM, approaching
the best on PhysicsIQ, and achieving the lowest error on Physion. Unlike
dense video generation, MPC directly forecasts sparse trajectories and
explicitly conditions their representations on spatial motion relevance,
providing a targeted inductive bias for point-level future prediction.
These gains incur modest overhead. Relative to Myriad$\dagger$, MPC increases
parameters from 665M to 674.8M (1.5\%), while throughput decreases from
155 to 147 samples/min (5.2\%) on the same V100 setup. Thus, motion-prior
conditioning consistently improves forecasting accuracy with limited
additional computation.

\noindent\textbf{Qualitative results.}
Fig.~\ref{fig:qualitative} further compares predicted trajectories across representative
scenes from the three benchmarks. Video-generation baselines often exhibit
trajectory drift, excessive displacement, or motion that extends beyond the
corresponding objects. Myriad produces more structured point trajectories, but
can still deviate from the ground-truth motion in challenging interactions.
In contrast, MPC generally yields cleaner and more object-aligned trajectories,
better preserving localized motion while suppressing spurious displacement in
nearby static regions. These observations are consistent across diverse
open-set scenes and structured physical interactions.
The qualitative results complement the quantitative improvements and illustrate
the effect of motion-prior conditioning at the trajectory level. By explicitly
modeling spatial motion relevance and querying it as points evolve, MPC provides
location-dependent guidance for future-motion prediction. This supports our
central hypothesis that explicitly modeling \emph{where motion is relevant}
can improve the prediction of \emph{where points will move next}.

\subsection{Ablation Studies}
\label{sec:ablation}

We conduct ablations on OWM-95 to examine the key design choices
of MPC. Unless otherwise specified, all variants share the same training data,
forecasting backbone, optimization settings, and Best-5 evaluation protocol.

\noindent\textbf{
How to condition on motion relevance?}
Figs~\ref{fig:ablation_study}(a), (b), and (d) examine how motion relevance conditions point representations.
In Fig.~\ref{fig:ablation_study}(a), Vector FiLM achieves the lowest Best-5 error (0.0396), outperforming no
conditioning (0.0460), scalar gating (0.0546), and concatenation (0.0485).
This shows that motion relevance is most effective as feature-wise modulation,
rather than as an appended feature or uniform rescaling signal.
Fig.~\ref{fig:ablation_study}(b) further favors post-query conditioning
(0.0396) over pre-query (0.0453) and post-embedder (0.0471), indicating
that the prior is most useful after point-specific queries are formed and
before future-motion prediction. Finally, conditioning both visual and motion
streams (0.0396) outperforms conditioning either the visual (0.0444) or
motion (0.0433) stream alone (Fig.~\ref{fig:ablation_study}(d)). These results support using point-specific motion relevance to adaptively
modulate both visual context and motion state.

\noindent\textbf{How strongly should the motion prior be supervised?}
Fig.~\ref{fig:ablation_study}(c) evaluates the auxiliary prior-loss weight
$\lambda_{\mathrm{prior}}$. Without prior supervision, the error is 0.0501;
moderate supervision improves performance to 0.0424 with
$\lambda_{\mathrm{prior}}\!\!=\!\!1$ and 0.0396 with
$\lambda_{\mathrm{prior}}\!\!=\!\!3$. Increasing the weight to
$\lambda_{\mathrm{prior}}\!\!=\!\!10$ degrades performance to 0.0494.
This suggests that explicit supervision helps learn useful motion relevance,
while overemphasizing the auxiliary objective can interfere with trajectory
forecasting. We therefore use $\lambda_{\mathrm{prior}}\!\!=\!\!3$ in the full model.

\noindent\textbf{What makes an effective motion prior?}
Figs~\ref{fig:ablation_study}(e) and (f) examine how the prior is constructed
and used. The full MPC design achieves 0.0396, compared with 0.0513 for
static querying, 0.0422 for a global prior, and 0.0512 for raw sparse
motion (Fig.~\ref{fig:ablation_study}(e)). Static querying highlights the
importance of retrieving relevance at each trajectory's evolving location,
while the global-prior comparison shows the benefit of preserving spatially
varying motion relevance. The improvement over raw sparse motion further
supports learning a scene-aware prior rather than directly using observed
motion as conditioning. Consistently, Fig.~\ref{fig:ablation_study}(f) shows
that combining visual context and sparse motion performs best (0.0396),
compared with visual-only (0.0502) and sparse-motion-only (0.0521)
inputs. This confirms their complementary roles: visual features provide dense
scene context, while sparse trajectories provide direct evidence of observed
dynamics.

\subsection{Discussion}

\noindent\textbf{Reliability of motion-prior supervision.}
MPC uses grayscale frame differences to provide dense and inexpensive
supervision for motion relevance. However, temporal appearance changes
are only an indirect cue to physical motion and can also arise from
illumination variations, shadows, reflections, and camera motion.
Table~\ref{tab:prior_robustness_main} examines the effect of such
perturbations on OWM-95. Although appearance corruption and camera
motion can reduce prior localization accuracy, the resulting
forecasting errors remain comparable to that obtained with the
original supervision. This suggests that the forecasting model can
benefit from the learned spatial prior despite imperfect supervision.
Nevertheless, the prior should be viewed as an approximation of
motion relevance rather than a direct estimate of physical motion.

\begin{table}[t]
\centering
\small
\setlength{\tabcolsep}{5pt}
\begin{tabular}{lcc}
\toprule
{Setting} & {Prior AP} $\uparrow$ &
{Best-5} $\downarrow$ \\
\midrule
No prior & 0.1717 & 0.0501 \\
Original grayscale (\textbf{Ours}) & \textbf{0.2414} & 0.0396 \\
Flickering illumination & 0.2160 & \textbf{0.0364} \\
Shadows & 0.2380 & 0.0370 \\
Compression artifacts & 0.2401 & 0.0376 \\
\midrule
Low camera motion & 0.2127 & 0.0379 \\
High camera motion & 0.1511 & 0.0383 \\
\bottomrule
\end{tabular}
\caption{Robustness of motion-prior supervision to appearance
perturbations and camera motion on OWM-95.}
\label{tab:prior_robustness_main}
\end{table}

\noindent\textbf{Beyond generic trajectory refinement.}
MPC differs from trajectory-refinement approaches in where motion
information enters the forecasting process. Rather than refining
completed trajectory predictions, MPC queries a spatially varying
motion prior at each point's evolving location and uses the resulting
relevance to condition its visual and motion representations before
displacement prediction. We compare MPC with an adapted SmartRefine
baseline \cite{zhou2024smartrefine} in Table~\ref{tab:smartrefine_main}. MPC achieves lower
Best-5 errors on OWM and PhysicsIQ and comparable performance on
Physion. These results support the value of explicitly modeling
spatial motion relevance during representation learning, rather than
relying solely on post-prediction refinement.

\begin{table}[t]
\centering
\small
\setlength{\tabcolsep}{5pt}
\begin{tabular}{lccc}
\toprule
{Method} & {OWM} $\downarrow$ &
{PhysicsIQ} $\downarrow$ &
{Physion} $\downarrow$ \\
\midrule
Myriad$\dagger$ & 0.042 & 0.104 & 0.053 \\
+ SmartRefine & 0.041 & 0.104 & \textbf{0.045} \\
MPC (\textbf{Ours}) & \textbf{0.037} & \textbf{0.102} & \textbf{0.045} \\
\bottomrule
\end{tabular}
\caption{Comparison with an adapted trajectory-refinement baseline \cite{zhou2024smartrefine}
using Best-5 trajectory error.}
\label{tab:smartrefine_main}
\end{table}

\noindent\textbf{Dataset-dependent effects of motion conditioning.}
MPC consistently improves over the matched Myriad$\dagger$ baseline
on OWM, PhysicsIQ, and Physion (Table~1), demonstrating the benefit
of explicitly incorporating spatial motion relevance under a
limited-data regime. However, extended component ablations in the Appendix show that the relative benefits
of individual conditioning designs vary across benchmarks.
This suggests that the effectiveness of particular motion-prior
configurations depends on the underlying scene dynamics and
evaluation domain. Overall, MPC provides a useful conditioning
mechanism for sparse trajectory forecasting, while its component
designs may require further adaptation to different environments. See Appendix for further discussion.

\section{Conclusion}

We introduced MPC, a motion-aware framework for data-efficient trajectory
forecasting. MPC explicitly models \emph{where motion is relevant} through a
spatial motion prior, dynamically queries it along each evolving trajectory,
and uses the resulting point-specific relevance to condition visual and motion
representations. This provides an explicit motion-aware inductive bias without
changing the trajectory prediction space. Experiments on OWM, PhysicsIQ, and
Physion show consistent gains using only 0.04M training videos,
highlighting the effectiveness of motion-prior conditioning for learning
diverse future dynamics with limited data.


\section*{Acknowledgments}

Jingxi Zhang is supported by the ARC Next Gen Machine Visual Understanding Postaraduate Research
Scholarship and the Grifith University International Postgraduate Research Scholarship.
Lei Wang proposed the algorithm and developed the theoretical framework, while Jingxi Zhang implemented the code and performed the experiments.

We thank the anonymous reviewers for their invaluable insights and constructive feedback, which have contributed to improving our work.

This work was supported by the Australian Research Council (ARC) under Industrial Transformation Research Hub Grant IH180100002. 

This work was also supported by the National Computational Merit Allocation Scheme 2026 (NCMAS 2026; Lead CI: Lei Wang), with computational resources provided by NCI Australia, an NCRIS-enabled capability supported by the Australian Government.

\bibliography{aaai2027}



%
%
%

\appendix

\section{Dataset Preparation}
\label{app:dataset}

\noindent\textbf{Training corpus.}
We train all models on a compact trajectory-forecasting corpus containing
38,780 short training samples, i.e., approximately 0.04M 16-frame clips. The
corpus combines real-world Internet videos captured from internet with Kubric-generated synthetic
videos. To ensure all the samples match the model input, we firstly standardized each source video to a square $512 \times 512$
format by resizing the shorter side to 512 pixels and then taking a centered
square crop to preserves the original frame rate while removing aspect-ratio
variation before trajectory extraction. The final corpus combines 26,545
real-world motion samples with 12,235 additional synthetic samples packaged in the same format. We ensure that all controlled experiments use
the same shards, point tracks, preprocessing, and train/validation protocol for
MPC and the original Myriad baseline.

\noindent\textbf{Motion-window trajectory extraction.}
For each captured video, trajectories are extracted from
overlapping 16-frame windows with a stride of 1. Rather than
sampling query points uniformly over the image, we firstly identify regions that contain reliable
motion evidence by propressing.

Specifically, we convert all frames to grayscale domain, and compute
dense motion score as the maximum absolute
difference between each frame and the first frame in the
window. The resulting score map is Gaussian-smoothed,
thresholded using Otsu thresholding together with an
82nd-percentile motion threshold and a minimum
intensity-change threshold, and finally refined by
morphological opening and closing. Connected motion
components are ranked according to their average motion
score weighted by component size, and only the highest-score
regions are retained as candidate motion supports.
Then we sample Query points from the first frame within
these motion supports using a texture-aware strategy. The
sampler favors locations with strong Sobel gradient responses
while enforcing sufficient spatial separation between selected
points. Each window contains up to 128 motion-biased query
points together with 32 uniformly distributed grid points for
fallback coverage. Consequently, the extracted trajectories
remain spatially well distributed while concentrating sampling
density in regions where reliable motion can be observed.

\noindent\textbf{Pseudo-track generation and filtering.}
We use the PyTorch TAPNext tracker with a TAPNext++ checkpoint at
$256 \times 256$ resolution. After all query points are initialized on the first frame
and tracked online through the 16-frame clip, the resulting tracks will be mapped
back to the original $512 \times 512$ crop. And then we will retain the track only if they are
visible and remains inside
the frame. Finally, we conduct jump filter to removes implausible frame-to-frame
motion spikes to help us produces continuous pseudo ground-truth trajectories over
the full 16-frame window.

\noindent\textbf{Packaging.}
For every accepted window, we first shuffle the retained trajectories using a
fixed random seed and partition them into groups of 16 tracks. Each group is
then treated as an individual training sample. We therefore construct a WebDataset
sample containing the encoded 16-frame video clip, normalized point
trajectories, visibility logits, certainty scores, and associated metadata.

For the trajectory representation, we store all tracks in normalized
$(y,x)$ coordinates within $[-1,1]$, together with the corresponding video and
metadata. Since only fully validated trajectories are retained during
preprocessing, we assign all visibility logits a high positive value to
indicate that every stored track is visible throughout the clip.

\noindent\textbf{Training-time usage.}
During training, we first convert the stored normalized $(y,x)$ trajectories
to normalized $(x,y)$ coordinates in $[0,1]$ and load the first frame as the
visual observation $I_0$. We next compute point displacements from consecutive
trajectory positions, so that each 16-frame sample provides 16 point locations
and 15 displacement supervision targets. When dense motion-prior supervision is enabled, we additionally use the
remaining video frames to construct an auxiliary temporal-change target from
adjacent grayscale frame differences. This target is used solely for
supervising motion-prior estimation during training and is never used as an
input to trajectory forecasting.

At inference stage, MPC receives only the first frame, the initial query points,
the given initial motion state, and its own recursively predicted motion. No
future video frames or auxiliary supervision signals are available, ensuring
that training and inference remain causally consistent.

\noindent\textbf{Motion Prior Target Construction.}
The dense motion-prior estimator is trained with an auxiliary target derived
directly from temporal appearance change in the training clip.

For each 16-frame training sample, let $\tilde {I_t} \in [0,1]^{H \times W \times 3}$
denote the preprocessed RGB frame after the same resize normalization used
by the training data loader,
\begin{equation}
\tG_t(\vu) =
0.299 \tilde {I_t}^R(\vu)
+ 0.587 \tilde {I_t}^G(\vu)
+ 0.114 \tilde {I_t}^B(\vu).
\end{equation}

We convert each frame to grayscale using fixed
luminance weights and for each adjacent transition $(I_t, I_{t+1})$, and then compute a relative
temporal-change map with
\begin{equation}
\tD_t(\vu) =
\frac{|{G_{t+1}}(\vu) - {G_t}(\vu)|}
{\max_{\vv} |{G_{t+1}}(\vv) - {G_t}(\vv)| + \epsilon},
\qquad \epsilon=10^{-6}.
\end{equation}
Thus, the $\tD_t \in [0,1]$ measures where the image changes strongly relative to the
largest change in the same frame pair. We therefore capture dense appearance dynamics,
not ground-truth optical flow or point displacement. After constructing auxiliary targets for all adjacent frame pairs, we define
the supervised index set as
\begin{equation}
\mathcal{A}_{\rm sup}=\{0,\ldots,T-1\},
\end{equation}
which contains 15 supervision targets for a 16-frame training sample. Since
the motion-prior head operates at the visual feature resolution
$(H_f,W_f)$, each dense target is resized to $(H_f,W_f)$ using area
interpolation before supervision.
\begin{equation}
\tM_t^* = \mathcal{R}(\tD_t),
\qquad
\tD_t \in [0,1]^{H_f \times W_f},
t\in\mathcal{A}_{\mathrm{sup}}.
\end{equation}

The predicted motion prior is computed as
\begin{equation}
\tM_t=\operatorname{sigmoid}(\tL_t),
\end{equation}
where $\mathbf{L}_t$ denotes the predicted prior logits. We optimize
$\tM_t$ with the following masked weighted regression loss:
\begin{equation}
W_t(\vu) =
\mathbb{I}[{\tM_t}^*(\vu) > 0]
\left(1 + \alpha {\tM_t}^*(\vu)\right),
\end{equation}
\begin{equation}
\mathcal{L}_{\rm prior}
=
\frac{
\sum_{t \in \mathcal{A}_{\rm sup}}
\sum_{\vu}
W_t(\vu)
\left({\tM_t}(\vu) - {\tM_t}^*(\vu)\right)^2
}{
\sum_{t \in \mathcal{A}_{\rm sup}}
\sum_{\vu} {W_t}(\vu) + \epsilon
}.
\end{equation}

Although the formulation allows confidence-aware weighting
through $\alpha$, preliminary experiments showed no
consistent benefit. We therefore set $\alpha=0$ throughout
all experiments, reducing the objective to a binary masked
regression loss. In our final training objective, this auxiliary loss is combined with
the trajectory forecasting loss:
\begin{equation}
\mathcal{L} = \mathcal{L}_{\rm flow}
+ \lambda_{\rm prior}\mathcal{L}_{\rm prior}.
\end{equation}

Importantly, future frames are used only to construct $\tM_t^*$ during training.
At inference time, MPC receives only the initial visual observation, the
available point-motion state, and its own autoregressive motion predictions.

\begin{table}[!t]
\centering
\small
\setlength{\tabcolsep}{4pt}
\renewcommand{\arraystretch}{1.05}
\begin{tabularx}{\columnwidth}{@{}l>{\raggedright\arraybackslash}X@{}}
\toprule
Property & Configuration \\
\midrule
Real-world video samples & 26,545 \\
Synthetic video samples & 12,235 \\
Total training samples & 38,780 \\
Frames per sample & 16 \\
Prior-supervised transitions & 15 adjacent frame pairs \\
Point trajectories per sample & 16 \\
Trajectory extractor & TAPNext \\
Video preprocessing & Center crop to $512 \times 512$ \\
Tracker input resolution & $256 \times 256$ \\
Model input resolution & $512 \times 512$ \\
Stored track format & Normalized $(y,x)$ in $[-1,1]$ \\
Model track format & Normalized $(x,y)$ in $[0,1]$ \\
Prior target & Adjacent-frame grayscale change \\
Prior loss & Masked pixel-wise MSE \\
\bottomrule
\end{tabularx}
\caption{Configuration of the MPC training corpus and dense prior supervision.}
\label{tab:training_corpus}
\end{table}

\section{Evaluation Protocols}

\noindent\textbf{Evaluation benchmarks.}
We evaluate all methods on three complementary motion benchmarks using the
benchmark-provided annotated query points and a fixed 32-frame forecasting
horizon. OWM contains 95 open-set real-world videos covering diverse object,
human, animal, and environmental dynamics, with maximum of 11 annotated query points
per video. Physics-IQ contains 97 videos designed to test diverse physical
dynamics and object interactions, with maximum of 22 annotated query points per video.
Physion contains 132 videos of structured physical interactions, including
collision, containment, support, and object stability, with maximum of 11 annotated
query points per video. For each benchmark, all methods are evaluated using
the same query points, prediction horizon, visibility handling, and
Best-5/Best-5Min evaluation protocol.

\noindent\textbf{Trajectory error.}
The model predicts future motion as a sequence of displacement increments,
which are recursively accumulated into point locations:
\begin{equation}
    \hat{\vp}^{(k)}_{n,t+1,i}
    =
    \hat{\vp}^{(k)}_{n,t,i}
    +
    \Delta \hat{\vp}^{(k)}_{n,t,i}.
\end{equation}
Evaluation is performed on the resulting point trajectories rather than on
the displacement increments directly. For video $n$ and stochastic rollout
$k$, we compute the trajectory mean-squared error over the 32-frame
forecasting window as
\begin{equation}
    e^{(k)}_n
    \!=\!
    \frac{1}{T|\mathcal{Q}_n|}
    \sum_{t=0}^{T-1}
    \sum_{i\in\mathcal{Q}_n}
    \left\|
    \hat{\vp}^{(k)}_{n,s_n+t,i}
    \!-\!
    \vp_{n,s_n+t,i}
    \right\|_2^2 ,
    \quad T\!=\!32,
\end{equation}
where $\mathcal{Q}_n$ denotes the annotated query points for video $n$, and
$s_n$ is the benchmark-defined forecasting start frame. Coordinates are
evaluated in normalized image space. In our implementation, all annotated
query points are treated as valid during evaluation.

\noindent\textbf{Best-$K$ evaluation.}
To ensure each method generates $K$ independent stochastic trajectory rollouts for the
same input context, we compute the trajectory error for each rollout and keep
the best one for each video:
\begin{equation}
    \mathrm{Best}\text{-}K
    =
    \frac{1}{|\mathcal{D}|}
    \sum_{n\in\mathcal{D}}
    \min_{1\le k\le K} e^{(k)}_n .
\end{equation}
In the main table comparsion, the Best-5 uses five stochastic rollouts per video, which the Lower values indicate better point-level trajectory forecasting.

\textbf{Best-5Min evaluation.}
The protocol Best-5Min evaluates stochastic forecasting under a fixed five-minute
wall-clock budget for each test video. In our implementation, the model
generates trajectory rollouts in batches of size 64 until the time budget is
exhausted, while always producing at least five rollouts. Since generation is
batched, the final completed batch is kept even if it slightly exceeds the
nominal budget. Let $K^{5{\rm min}}_{m,n}$ be the number of completed rollouts
generated by method $m$ for video $n$ under this protocol. We therefore conduct the
same trajectory error as in Best-$K$, but take the minimum over all completed
rollouts:
\begin{equation}
    \mathrm{Best}\text{-}5\mathrm{Min}
    =
    \frac{1}{|\mathcal{D}|}
    \sum_{n\in\mathcal{D}}
    \min_{1\le k\le K^{5{\rm min}}_{m,n}}
    e^{(k)}_n .
\end{equation}
The metric is evaluated on the same 32-frame forecasting window and the same
annotated query points as Best-5; only the number of sampled stochastic
rollouts differs. Throughput is defined as the number of completed trajectory
rollout hypotheses per minute, where one hypothesis corresponds to predicting
the complete future trajectory for all query points in a single input video. For the controlled comparison, Myriad$\dagger$ and MPC are evaluated using
the same implementation, the same OWM input sample, two warm-up iterations,
an ensemble batch size of 64, and a single NVIDIA V100 GPU.

\section{Model Block Details}

\label{app:model_blocks}

\begin{figure*}[!t]
    \centering
    \includegraphics[width=\textwidth]{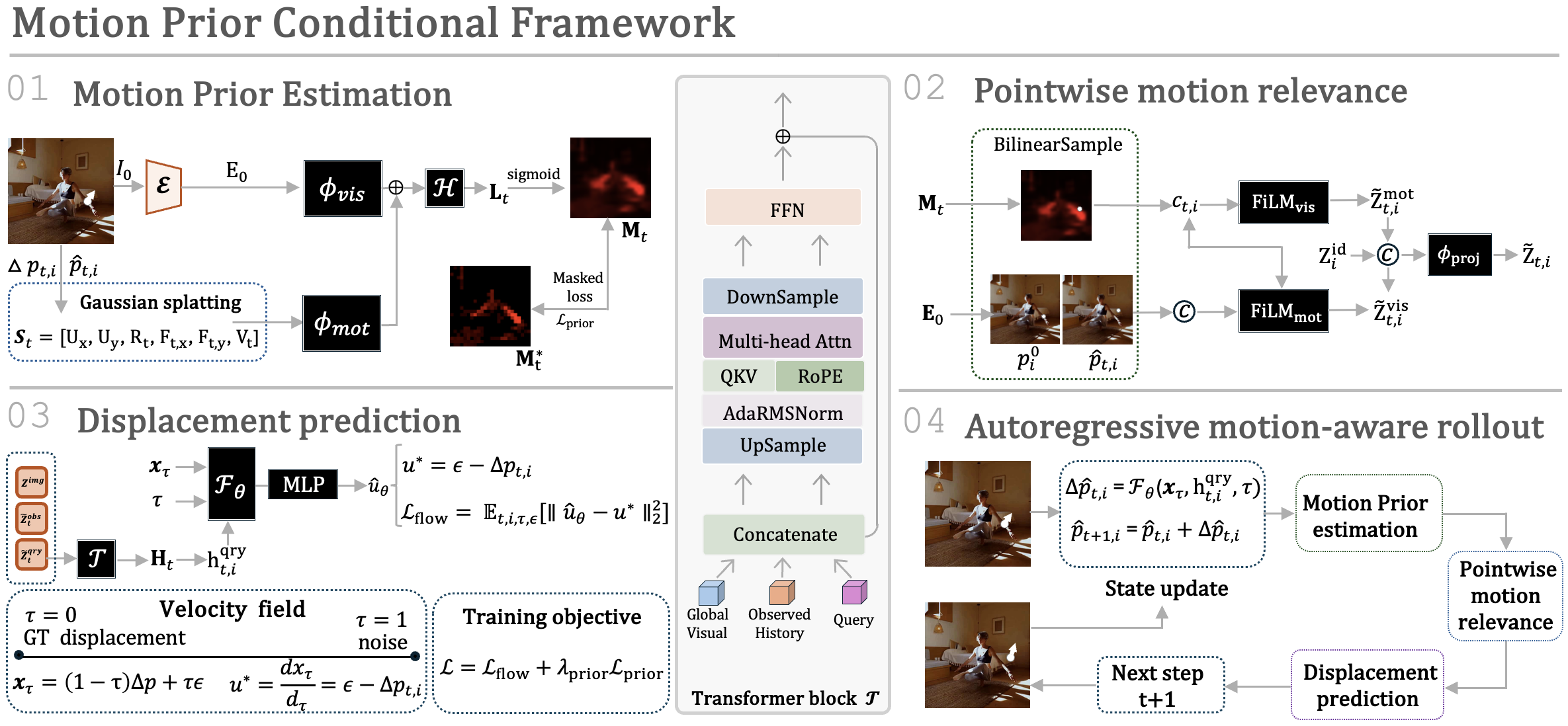}
    \caption{
     Overview of MPC. MPC estimates a step-adaptive dense \textit{motion prior} from the initial visual feature map and the currently available sparse point-motion state. The prior is queried at each point's current location to obtain a \textit{pointwise motion relevance}, which Vector-FiLM conditions both the visual and motion representations before autoregressive transformer forecasting. A rectified-flow \textit{displacement prediction} head then predicts the next-point displacement. The updated trajectory recursively forms the motion state for the next forecasting step, enabling a closed-loop interaction between trajectory evolution and motion-prior estimation throughout \textit{autoregressive rollout}.
    }
    \label{fig:app_query_forecasting}
\end{figure*}

\begin{table*}[!t]
\centering
\small
\setlength{\tabcolsep}{4pt}
\renewcommand{\arraystretch}{1.05}
\label{tab:block_architecture}

\begin{tabular}{
@{}
>{\raggedright\arraybackslash}p{0.14\textwidth}
>{\raggedright\arraybackslash}p{0.30\textwidth}
>{\raggedright\arraybackslash}p{0.30\textwidth}
>{\raggedright\arraybackslash}p{0.21\textwidth}
@{}
}
\toprule
\textbf{Block}
& \textbf{Input}
& \textbf{Operation}
& \textbf{Output}\\
\midrule

$\mathcal E$
& Initial frame $I_0$
& DINOv3 feature extraction
& $\tE_0$\\

$\mathcal G$
& Point locations, displacements
& Gaussian splatting
& $\tS_t$\\

$\phi_{\rm vis}$
& $\tE_0$
& Visual projection 
& Projected visual features\\

$\phi_{\rm mot}$
& $\tS_t$
& Motion projection 
& Projected motion features\\

$\mathcal{H}$
& Projected visual/motion features
& Feature fusion, spatial head, and sigmoid
& Prior logits $\tL_t$ and map $\tM_t$\\

$\operatorname{sigmoid}$
& $\tL_t$ and current location $\bar{\vp}_{t,i}$
& Bilinear sampling and sigmoid
& Relevance score $c_{t,i}$\\

$\operatorname{FiLM}_{\operatorname{vis}}$
& Visual feature $\mathbf z^{\mathrm{vis}}_{t,i}$ and $c_{t,i}$
& Feature-wise scale and shift
& $\widetilde{\mathbf z}^{\mathrm{vis}}_{t,i}$\\

$\operatorname{FiLM}_{\operatorname{mot}}$
& Motion/query feature $\mathbf z^{\mathrm{mot}}_{t,i}$ and $c_{t,i}$
& Feature-wise scale and shift
& $\widetilde{\mathbf z}^{\mathrm{mot}}_{t,i}$\\

$\phi_{\rm proj}$
& Conditional visual/motion/ID features
& Concatenation and linear projection
& Motion-aware token $\widetilde{\mathbf z}_{t,i}$\\

$\mathcal{T}$
& Image, observed-history, and query tokens
& Autoregressive causal attention
& Query state $\mathbf h^{\mathrm{qry}}_{t,i}$\\

$\mathcal{F}_{\theta}$
& $\mathbf h^{\mathrm{qry}}_{t,i}$, flow state $\mathbf x_\tau$, and time $\tau$
& Conditional velocity prediction and integration
& Displacement $\Delta\widehat{\vp}_{t,i}$\\

\bottomrule
\end{tabular}

\caption{Block-level architecture of MPC. The table summarizes the computational pipeline of MPC by listing the input,
operation, and output of each functional block. Together, these blocks form a
step-adaptive motion-prior conditioning pipeline that augments the underlying
autoregressive forecaster while preserving its trajectory prediction objective.}

\end{table*}

\noindent\textbf{Problem formulation.}
Given an initial visual observation $I_0$, observed point trajectories, and a
set of query points, our goal is to forecast the future trajectory of each
query point. Let $\vp_{t,i}\in\R^2$ denote the location of point $i$ at time
$t$, and let
$\Delta\vp_{t,i}=\vp_{t+1,i}-\vp_{t,i}$ denote its displacement between
consecutive timesteps. Following autoregressive trajectory
forecasting, future trajectories are generated sequentially by
predicting the next displacement and updating each point as
    $\hat{\vp}_{t+1,i}
    =
    \hat{\vp}_{t,i}
    +
    \Delta\hat{\vp}_{t,i}$.
Stochastic displacement prediction allows this formulation to represent
multiple plausible future trajectories.
Existing approaches primarily predict future motion from visual
appearance and observed point dynamics, leaving the spatial relevance of
motion evidence to be captured implicitly by the forecasting representation.
We instead explicitly model this relevance as a conditioning prior. Our key
principle is that, before predicting where a point will move next, the model
should account for how motion-relevant its current spatial context is. This
motivates MPC, which introduces spatial motion
relevance into point representations before future displacement prediction.

\noindent\textbf{Motion-prior conditional forecasting.}
MPC keeps the autoregressive trajectory forecaster and its rectified-flow
displacement objective unchanged, and introduces motion awareness only through
representation-level conditioning. Given the initial observation $I_0$, we first
extract a dense visual feature map $\tE_0=\mathcal{E}(I_0)$. At forecasting step
$t$, the currently available point-motion state, consisting of each point's
current location $\hat{\vp}_{t,i}$ and displacement state
$\Delta\vp_{t,i}$, is rasterized by Gaussian splatting into a six-channel
spatial motion condition
\begin{equation}
\tS_t=[\tU_x,\tU_y,\tR_t,\tF_{t,x},\tF_{t,y},\tV_t],
\end{equation}
where $\tR_t$ represents local motion support, $\tF_{t,x}$ and $\tF_{t,y}$ encode
locally averaged displacement, and $\tV_t$ encodes motion magnitude.

The motion-prior estimator fuses sparse point-motion evidence with initial-frame
visual context. Specifically, $\tS_t$ and $\tE_0$ are projected into a shared spatial
feature space and processed by a lightweight dense prediction head:
\begin{equation}
\tL_t=\mathcal{H}(\phi_{\rm vis}(\tE_0)+\phi_{\rm mot}(\tS_t)), \qquad
\tM_t=\operatorname{sigmoid}(\tL_t),
\end{equation}
The resulting prior $\mathbf M_t$ is a dense map of motion relevance over the feature
grid. It is step-adaptive: as predicted trajectories evolve, both the sparse
motion condition used to construct $\tS_t$ and the locations at which the prior is
queried are updated.

For each point, MPC samples the dense prior at the point's current predicted
location:
\begin{equation}
c_{t,i}=\operatorname{sigmoid}({\rm BilinearSample}(\tL_t,\hat{\vp}_{t,i})),
\end{equation}
yielding a scalar relevance signal specific to that point and time step. This
signal modulates two complementary point representations through separate
Vector-FiLM layers. In the motion stream, the available displacement state is
embedded as a motion token, while query positions whose next displacement is
unknown use a learned query embedding. In the visual stream, the initial visual
feature map $\tE_0$ is sampled both at the point's current location
$\hat{\vp}_{t,i}$ and its initial location $\vp^0_i$, preserving
both evolving spatial context and a stable identity reference. The sampled
motion prior then produces feature-wise scale and shift parameters:
\begin{align}
    \tilde{\vz}^{\mathrm{vis}}_{t,i}
    &=
    \left(
        \mathbf{1}
        +
        \vgamma^{\mathrm{vis}}(c_{t,i})
    \right)
    \odot
    \vz^{\mathrm{vis}}_{t,i}
    +
    \vbeta^{\mathrm{vis}}(c_{t,i}),
    \nonumber \\
    \tilde{\vz}^{\mathrm{mot}}_{t,i}
    &=
    \left(
        \mathbf{1}
        +
        \vgamma^{\mathrm{mot}}(c_{t,i})
    \right)
    \odot
    \vz^{\mathrm{mot}}_{t,i}
    +
    \vbeta^{\mathrm{mot}}(c_{t,i}).
\end{align}
The conditioned motion feature, conditioned visual feature, and trajectory
identity embedding are projected into a motion-aware point token:
\begin{equation}
\tilde{\mathbf{z}}_{t,i}
=\phi_{\rm proj}([\tilde{\mathbf{z}}^{\rm mot}_{t,i},
\tilde{\mathbf{z}}^{\rm vis}_{t,i},\mathbf{z}^{\rm id}_i]).
\end{equation}

The autoregressive transformer then processes the global visual tokens, observed
history tokens, and current query tokens under a causal attention mask:
\begin{equation}
\tZ_t=[\tZ^{\rm img},\tilde{\tZ}^{\rm obs}_t,\tilde{\tZ}^{\rm qry}_t].
\end{equation}
For each query point, the corresponding hidden state
$\mathbf{h}^{\rm qry}_{t,i}$ conditions the rectified-flow displacement head.
The head predicts the velocity field of the displacement probability path,
\begin{equation}
\hat{\mathbf{u}}_\theta
=\mathcal{F}_\theta(\mathbf{x}_\tau,\tau,\mathbf{h}^{\rm qry}_{t,i}),
\end{equation}
and inference integrates this field to obtain the next displacement
$\Delta\hat{\vp}_{t,i}$. The trajectory is then updated as
\begin{equation}
\hat{\vp}_{t+1,i}
=\hat{\vp}_{t,i}+\Delta\hat{\vp}_{t,i}.
\end{equation}
This updated trajectory state is fed back to construct the next motion condition
$\tS_{t+1}$, making the prior estimation, pointwise querying, and displacement
prediction recurrently coupled throughout rollout.

\begin{algorithm}[!t]
\caption{Teacher-forced MPC training}
\label{alg:mpc_training}
\small
\begin{algorithmic}[1]
\REQUIRE Frames \{$I_t\}_{t=0}^{T}$, tracks $\{\vp_{t,i}\}$,
visibility masks, dense targets $\{\tM_t^*\}_{t=0}^{T-1}$, $N$ denote the number of query points.
\STATE Encode the initial frame: $\tE_0 \leftarrow \mathcal E_\theta(I_0)$.
\STATE Form teacher-forced displacements:
$\Delta \vp_{t,i}\leftarrow \vp_{t+1,i}-\vp_{t,i}$.
\STATE Construct observed tokens and query tokens from the same teacher-forced
states $\{ \vp_{t,i},\Delta \vp_{t,i}\}$.
\STATE Rasterize point-motion states:
$\tS_t\leftarrow\mathcal G(\{\vp_{t,i},\Delta \vp_{t,i}\}_{i=1}^{N})$.
\STATE Predict dense priors:
$(\tL_t,\tM_t)\leftarrow\mathcal P_\theta(\tE_0,\tS_t)$.
\STATE Query the prior at teacher-forced point locations:
$
c_{t,i}=\operatorname{sigmoid}({\rm BilinearSample}(\tL_t,\hat{\vp}_{t,i})),
$
\STATE Apply dual-stream Vector FiLM and build motion-aware point tokens.
\STATE Process $[\tZ^{\rm img},\tilde{\tZ}^{\rm obs}_t,\tilde{\tZ}^{\rm qry}_t]$ with the query-causal
transformer.
\STATE Compute rectified-flow loss on query displacements:
$\mathcal L_{\rm flow}$.
\STATE Compute masked dense-prior loss:
$\mathcal L_{\rm prior}$ between {$\tM_t$} and {$\tM_t^*$}.
\STATE Update $\theta$ using
$\mathcal L=\mathcal L_{\rm flow}+\lambda_{\rm prior}\mathcal L_{\rm prior}$.
\end{algorithmic}
\end{algorithm}

\begin{algorithm}[!t]
\caption{Autoregressive MPC inference}
\label{alg:mpc_inference}
\small
\begin{algorithmic}[1]
\REQUIRE Initial frame $I_0$, initial query points $\vp_{0,i}$,
given first motion $\Delta \vp_{0,i}$, horizon $T$, rollouts $K$.
\STATE Encode once: $\tE_0\leftarrow\mathcal E_\theta(I_0)$.
\FOR{$k=1,\ldots,K$}
    \STATE Initialize $\hat{\vp}^{(k)}_{1,i}
    \leftarrow \vp_{0,i}+\Delta \vp_{0,i}$.
    \STATE Initialize transformer cache with image tokens and known motion tokens.
    \FOR{$t=1,\ldots,T-1$}
        \STATE Build $\tS_t^{(k)}$ from current locations and lastest displacement.
        \STATE Estimate $(\tL_t^{(k)},\tM_t^{(k)})\leftarrow
        \mathcal P_\theta(\tE_0,\tS_t^{(k)})$.
        \STATE Query $c_{t,i}^{(k)}\leftarrow        \operatorname{sigmoid}({\rm BilinearSample}(\tL_t^{(k)},\hat{\vp}_{t,i}^{(k)}))$.
        \STATE Build FiLM-conditioned query token and run cached causal transformer.
        \STATE Sample $\Delta\hat{\vp}_{t,i}^{(k)}$ with the rectified-flow
        head using Euler integration from $\tau=1$ to $\tau=0$.
        \STATE Update
        $\hat{\vp}_{t+1,i}^{(k)}
        \leftarrow \hat{\vp}_{t,i}^{(k)}
        +\Delta\hat{\vp}_{t,i}^{(k)}$.
    \ENDFOR
\ENDFOR
\RETURN $K$ stochastic trajectory samples.
\end{algorithmic}
\end{algorithm}

\section{Additional Methodological Clarifications}
\label{app:method_clarifications}

\noindent\textbf{Autoregressive reconstruction of the spatial motion condition.}
At each forecasting step, MPC reconstructs the spatial motion
condition by re-rasterizing all currently available historical
point locations and preceding displacements using Gaussian
splatting. The condition is therefore recomputed from the
available trajectory history rather than incrementally updating
the previous spatial map. The initial-frame visual features
remain fixed, while the motion condition evolves as additional
predicted trajectory states become available.

\noindent\textbf{Training and inference consistency.}
The motion-prior estimator uses only initial-frame visual
features and currently available point locations and preceding
displacements. During training, ground-truth historical states
are used under teacher forcing, whereas predicted states are
fed back autoregressively at inference. The future frame
$I_{t+1}$ is used only to construct the auxiliary temporal-change
supervision target during training; it is never provided as an
input to the prior estimator or trajectory forecaster. Likewise,
the target displacement is used by the flow-matching forecasting
objective and does not contribute to constructing the spatial
motion condition. Thus, neither future-frame information nor
target displacement is used as an input to the forecasting
pipeline.

\noindent\textbf{Feature conditioning and displacement prediction.}
The motion relevance signal modulates the visual and motion
representations through vector-valued FiLM. The resulting
conditioned features are fused into point tokens and processed
by the autoregressive transformer. These representations
subsequently condition the rectified-flow velocity network
for stochastic displacement prediction. Therefore, FiLM
modulates the learned representations used for forecasting;
it does not directly modify or prescribe the predicted
displacements. 

\begin{table*}[tbp]
\centering
\small
\setlength{\tabcolsep}{3pt}
\renewcommand{\arraystretch}{1.06}
\begin{tabular}{
@{}
>{\raggedright\arraybackslash}p{0.21\textwidth}
>{\raggedright\arraybackslash}p{0.26\textwidth}
>{\raggedright\arraybackslash}p{0.21\textwidth}
>{\raggedright\arraybackslash}p{0.26\textwidth}
@{}
}
\toprule

\multicolumn{4}{c}{\textbf{Data and Backbone}}\\
\midrule
\textbf{Property} & \textbf{Value}
& \textbf{Property} & \textbf{Value}\\
\midrule

Training samples
& $38{,}780$ short trajectory samples
& Frames per sample
& $16$\\

Point tracks/sample
& $16$
& Input crop resolution
& $512\times512$\\

Visual encoder
& DINOv3 ViT-L/16
& Encoder status
& Fine-tuned\\

DINOv3 input resize
& $384\times384$
& Feature/prior resolution
& $24\times24$\\

Trajectory coordinates
& Normalized image coordinates
& Time scaling factor
& $30$\\

\midrule
\addlinespace[2pt]
\multicolumn{4}{c}{\textbf{Optimization}}\\
\midrule

Optimizer
& AdamW
& Base learning rate
& $3\times10^{-5}$\\

Weight decay
& $10^{-2}$
& LR schedule
& Linear warm-up and decay\\

Warm-up steps
& $1{,}000$
& Global batch size
& $8$\\

Per-GPU batch size
& $2$
& Gradient accumulation
& $1$\\

Training hardware
& $4\times$ V100
& Numerical precision
& bfloat16 autocast\\

Gradient clipping
& Max norm $1.0$
& Random seed
& $42+\mathrm{rank}+\mathrm{start\ step}$\\

Checkpoint selection
& Selected MPC checkpoint at $31$K steps
& Checkpoint sweep interval
& $1$K steps\\

\midrule
\addlinespace[2pt]
\multicolumn{4}{c}{\textbf{MPC Motion-Prior Configuration}}\\
\midrule

Motion condition
&
$\left[\tU_x,\tU_y,\tR,\right.\left.\tF_x,\tF_y,\tV\right]$
& Prior estimator input
& Visual features and sparse motion\\

Motion-prior source
& Learned dense prior
& Prior-map update
& Step-adaptive\\

Prior query
& Dynamic spatial query
& Query location
& Current point location\\

Conditioning operator
& Vector FiLM
& Conditioning streams
& Visual $+$ motion\\

Injection location
& Post-query
& Prior loss
& Masked weighted MSE\\

$\lambda_{\rm prior}$
& $3$
& Prior target weighting
& $\alpha=0$\\

\midrule
\addlinespace[2pt]
\multicolumn{4}{c}{\textbf{Evaluation and Inference}}\\
\midrule

Best-5 samples
& $5$
& Ensemble batch size
& $5$\\

Best-5Min budget
& $5$ min/sample
& Best-5Min minimum samples
& $5$\\

Evaluation window
& Best-$K$ over $32$ frames
& Metric
& Trajectory MSE\\

Visibility handling
& Validity mask
& Image feature caching
& Initial frame only\\

Flow Taylor order
& $1$
& Rectified-flow sampler
& Euler integration\\

Sampling steps
& $50$
& Integration direction
& $\tau:1\rightarrow0$\\

Base distribution
& $\mathcal N(\mathbf 0,\mathbf I)$
& CFG scale
& $1.0$\\

Speed benchmark batch size
& $64$
& Speed warm-up
& $2$ iterations\\

\bottomrule
\end{tabular}

\caption{Implementation configuration for MPC training and evaluation. All controlled comparisons use the same data preprocessing, autoregressive
forecasting backbone, optimizer, and evaluation protocol. MPC differs from the
matched baseline only by the learned dense motion prior and its pointwise
Vector-FiLM conditioning. Best-5 reports the oracle-best result over five
stochastic rollouts; Best-5Min keeps all completed rollouts within a five-minute
budget, with at least five samples.}
\label{tab:app_train_eval_config}
\end{table*}

\section{Training and Evaluation Parameters}

Table~\ref{tab:app_train_eval_config} reports the complete implementation
configuration used for training and evaluation. The table groups the settings
into four parts: data and backbone, optimization, motion-prior conditioning,
and stochastic inference. These settings
are shared by Myriad$\dagger$ and MPC model training, with MPC differing only in the addition of the dense prior estimator and dual-stream Vector-FiLM conditioning.

\begin{figure}[!t]
    \centering

    \includegraphics[width=0.98\columnwidth]{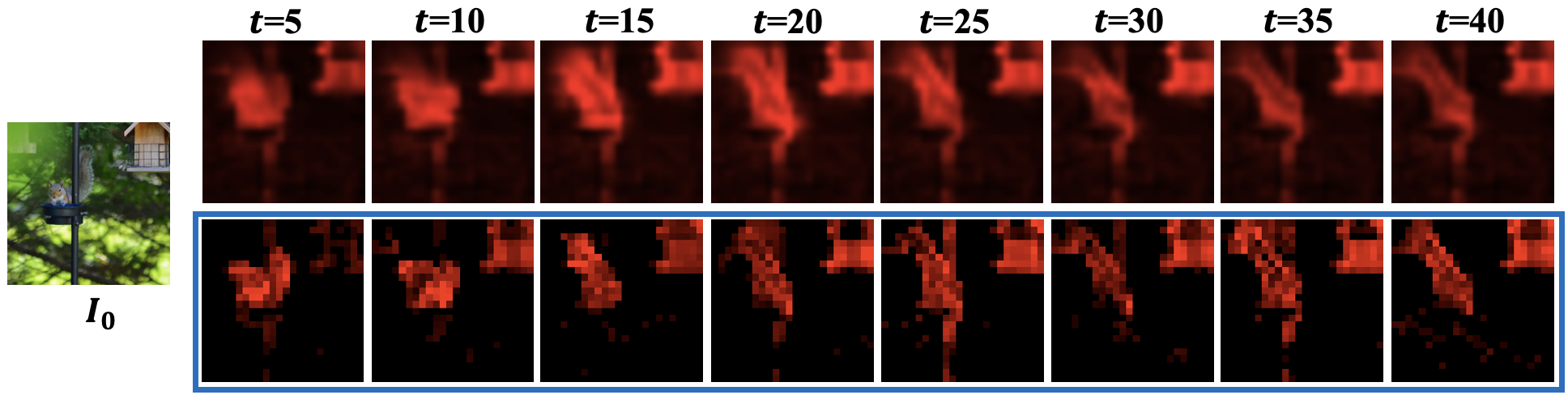}
    \vspace{2pt}

    \includegraphics[width=0.98\columnwidth]{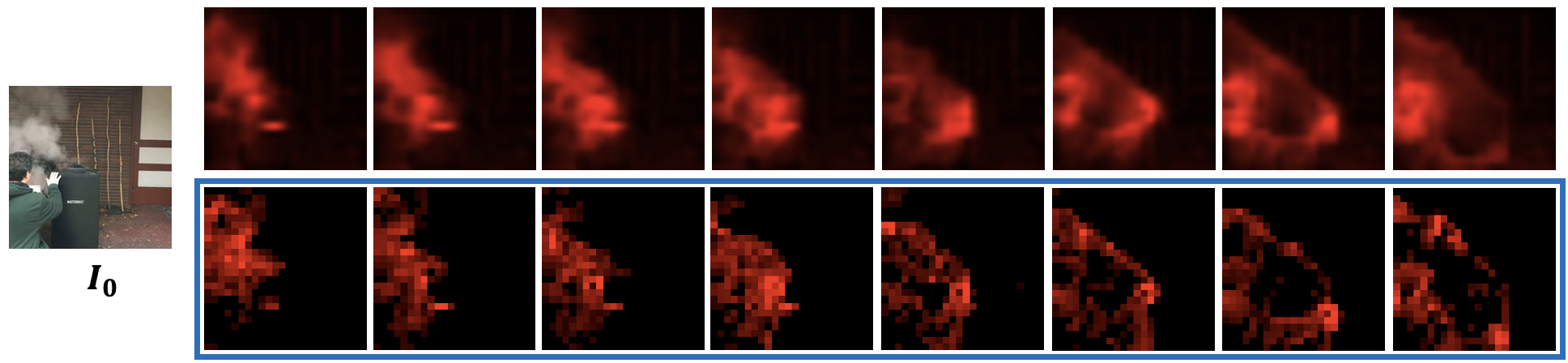}
    \vspace{2pt}

    \includegraphics[width=0.98\columnwidth]{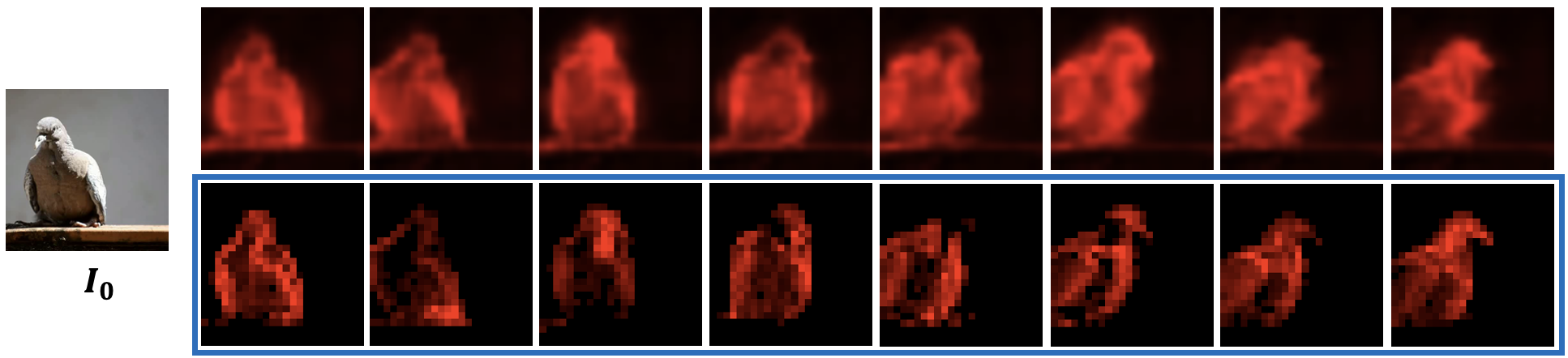}
    \vspace{2pt}

    \includegraphics[width=0.98\columnwidth]{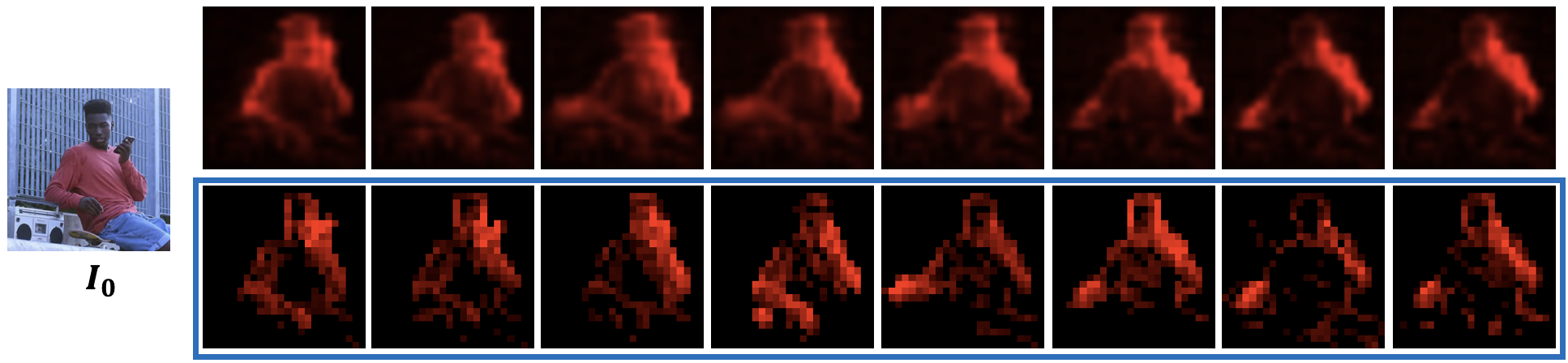}
    \vspace{2pt}

    \includegraphics[width=0.98\columnwidth]{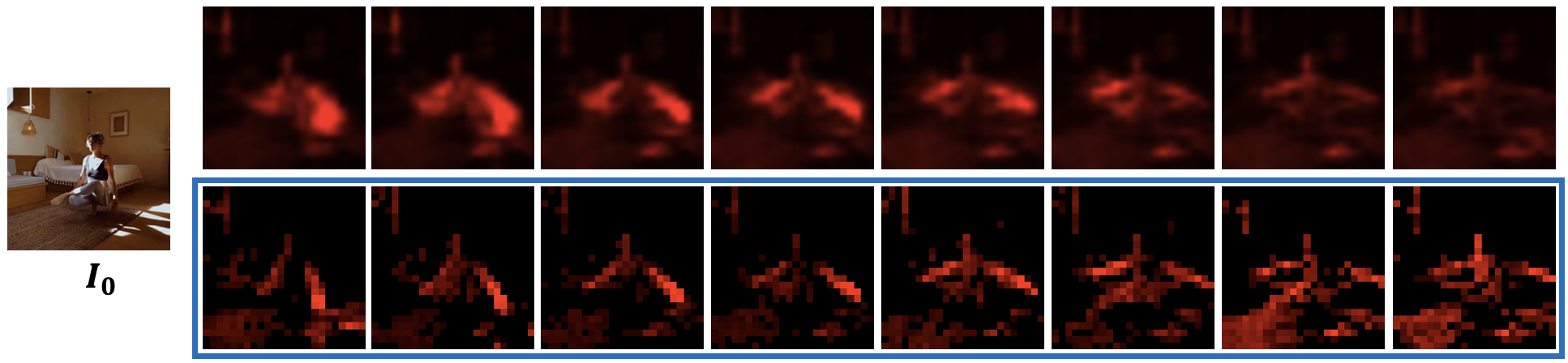}

    \caption{
        Additional qualitative results from five representative
        forecasting sequences. From top to bottom, each example visualizes the evolution of the
        predicted motion prior and the corresponding point trajectories
        under different scene dynamics.
        MPC consistently concentrates its conditioning response on
        motion-relevant regions, helping predicted trajectories remain
        aligned with moving objects while reducing drift toward static
        background areas.
    }
    \label{fig:five_vertical}
\end{figure}

\noindent\textbf{Teacher-forced training.}
Algorithm ~\ref{alg:mpc_training} details the teacher-forced optimization
procedure. During training, MPC does not recursively consume its own predicted
states. Instead, we construct every supervised transition directly from the
ground-truth trajectories. Given frames
$\{I_t\}_{t=0}^{T}$ and point tracks
$\{\vp_{t,i}\}$, we use only the initial frame $I_0$ as the visual
observation and compute the displacement targets as
\begin{equation}
\Delta \vp_{t,i}
=
\vp_{t+1,i}-\vp_{t,i},
\qquad
t=0,\ldots,T-1.
\end{equation}

For each forecasting step, we group the corresponding ground-truth point
locations and displacements into a sparse motion state and rasterize it as
$\tS_t$. The prior estimator then combines $\tS_t$ with the
initial-frame feature map $\tE_0$ to predict the dense prior
$\tM_t=\operatorname{sigmoid}(\tL_t)$. We query the prior logits at the current
teacher-forced point location $\vp_{t,i}$ to obtain the pointwise
relevance score $c_{t,i}$, which modulates both visual and motion
representations through Vector FiLM.

All query tokens are processed in a single transformer forward pass for
efficient training. However, the query-causal attention mask restricts each
token to the available trajectory history and prevents access to future point
states. The rectified-flow head is optimized using the displacement target
$\Delta \vp_{t,i}$, while the prior estimator is supervised independently
with the dense temporal-change target $\tM_t^*$. The two objectives are
combined as
\begin{equation}
\mathcal L
=
\mathcal L_{\rm flow}
+
\lambda_{\rm prior}\mathcal L_{\rm prior}.
\end{equation}
Thus, teacher forcing supplies stable step-wise motion states without changing
the causal information available to the trajectory predictor.

\noindent\textbf{Autoregressive inference.}
Algorithm~\ref{alg:mpc_inference} describes the test-time rollout. In contrast
to teacher-forced training, inference has no access to ground-truth future
locations, future displacements, dense supervision targets, or future video
frames. MPC encodes the initial frame once to obtain $\tE_0$ and
initializes the trajectory using the query locations and the given first motion
state.

At each forecasting step, we construct the sparse motion state from the
current predicted locations and the most recently predicted displacement. This
state is rasterized into $\tS_t$ and fused with the cached visual feature
map $\tE_0$ to estimate a step-specific dense prior. We then query the
prior at each point's current predicted location and use the resulting
relevance score to condition the next visual and motion representations.

The rectified-flow head samples the next displacement, after which the point
state is updated autoregressively as
\begin{equation}
\hat{\vp}_{t+1,i}
=
\hat{\vp}_{t,i}
+
\Delta\hat{\vp}_{t,i}.
\end{equation}
The updated state is subsequently used to re-estimate the prior for the next
step. MPC therefore forms a closed-loop forecasting process in which trajectory
evolution continuously updates the spatial motion prior, and the updated prior
in turn conditions the next displacement prediction.

\begin{figure}[!t]
    \centering

    \setlength{\tabcolsep}{0pt}
    \renewcommand{\arraystretch}{1.0}

    \begin{tabular}{
        @{}
        *{3}{>{\centering\arraybackslash}p{0.333\columnwidth}}
        @{}
    }
        \textbf{Myriad$\dagger$} &
        \textbf{MPC} &
        \textbf{GT}
        \\[-1pt]

        \multicolumn{3}{@{}c@{}}{%
            \includegraphics[
                width=\columnwidth
            ]{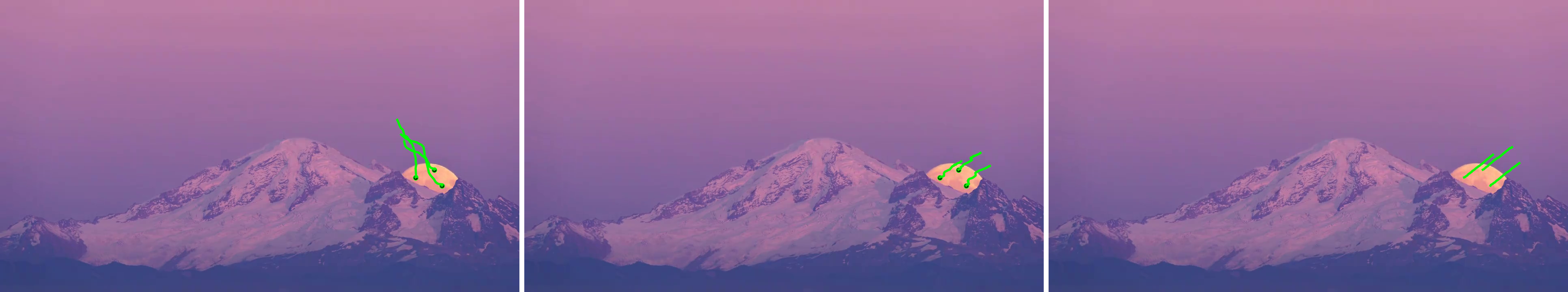}%
        }
        \\[2pt]

        \multicolumn{3}{@{}c@{}}{%
            \includegraphics[
                width=\columnwidth
            ]{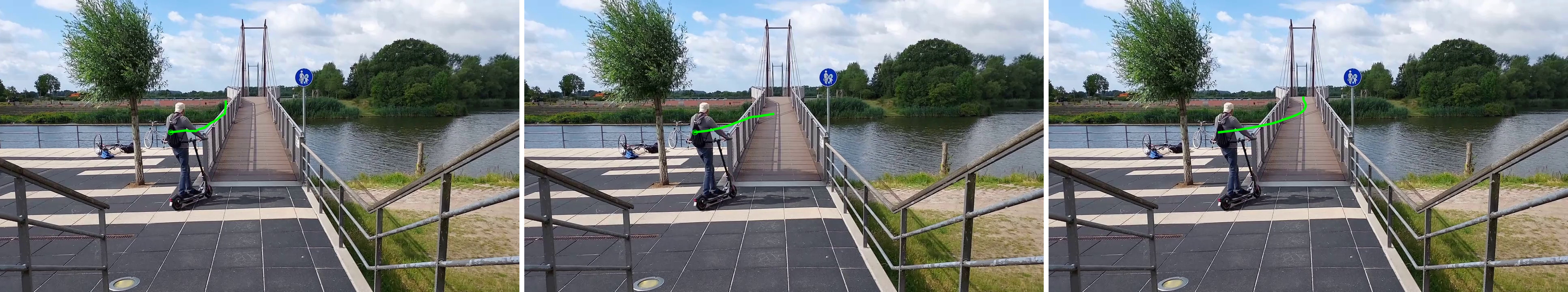}%
        }
        \\[2pt]

        \multicolumn{3}{@{}c@{}}{%
            \includegraphics[
                width=\columnwidth
            ]{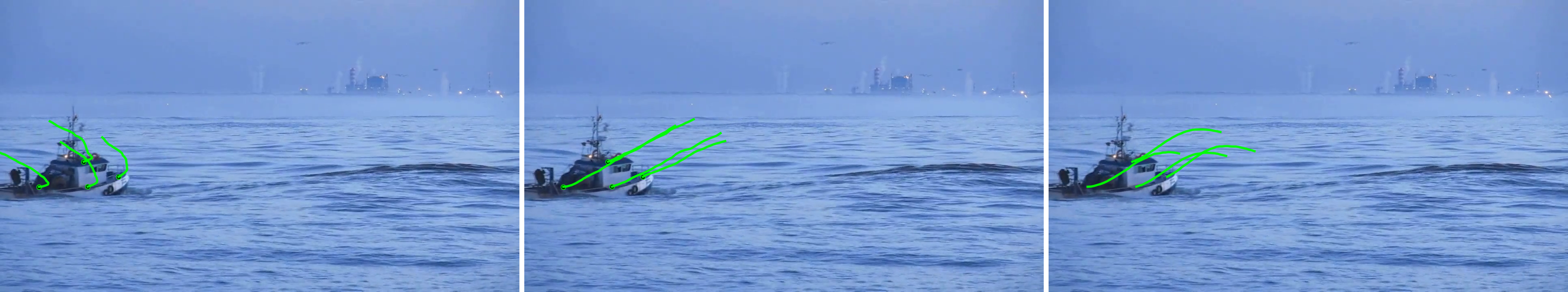}%
        }
        \\[2pt]

        \multicolumn{3}{@{}c@{}}{%
            \includegraphics[
                width=\columnwidth
            ]{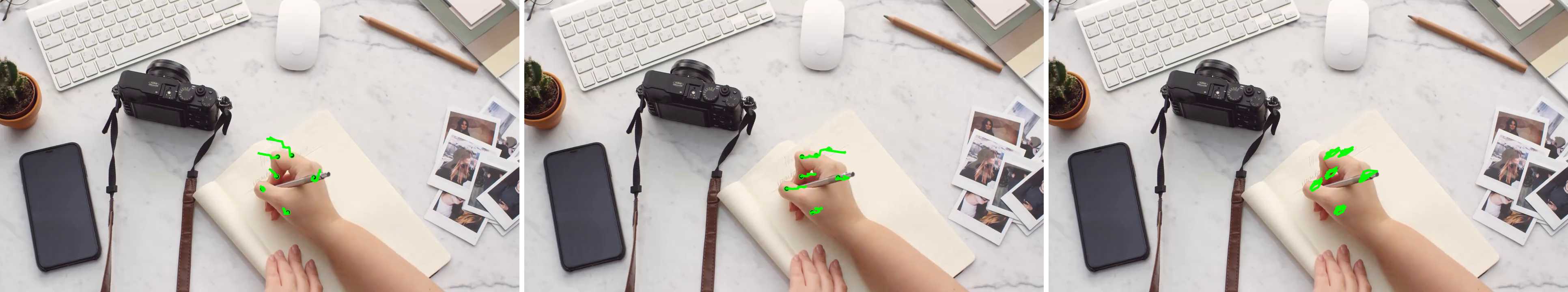}%
        }
        \\[2pt]

        \multicolumn{3}{@{}c@{}}{%
            \includegraphics[
                width=\columnwidth
            ]{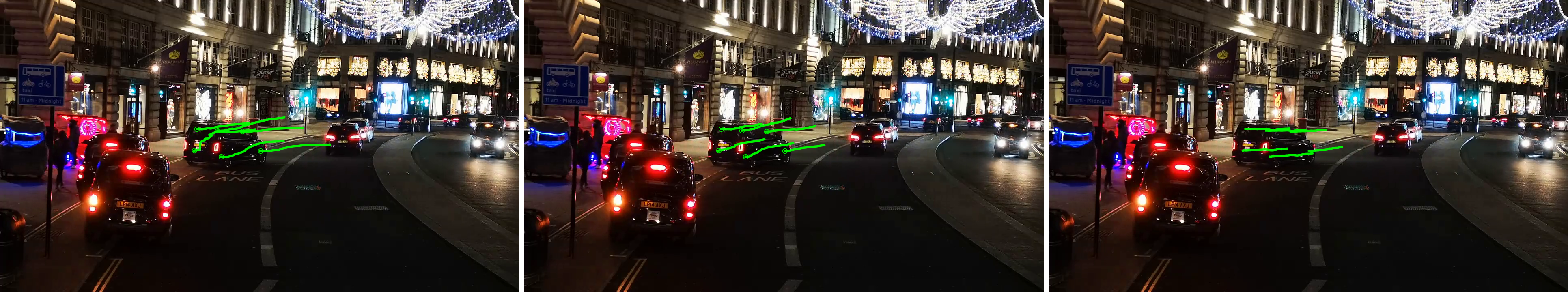}%
        }
        \\[2pt]

        \multicolumn{3}{@{}c@{}}{%
            \includegraphics[
                width=\columnwidth
            ]{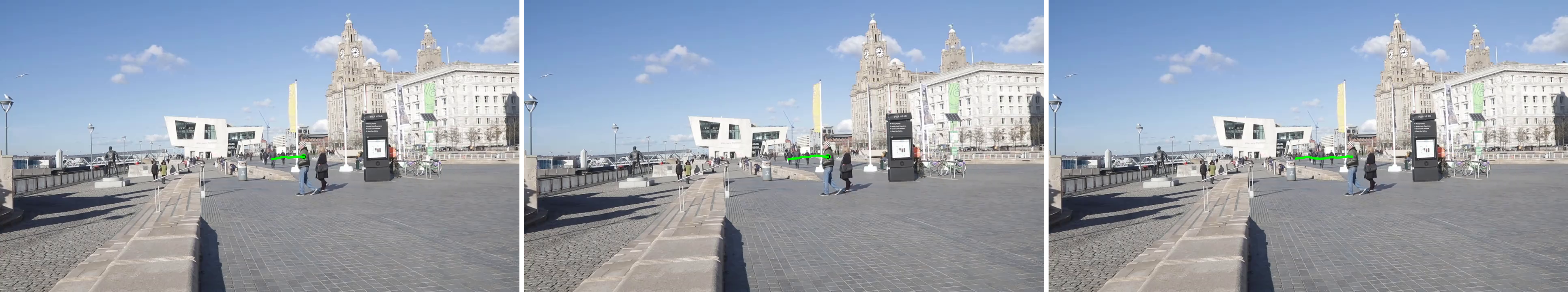}%
        }
        \\[2pt]

        \multicolumn{3}{@{}c@{}}{%
            \includegraphics[
                width=\columnwidth
            ]{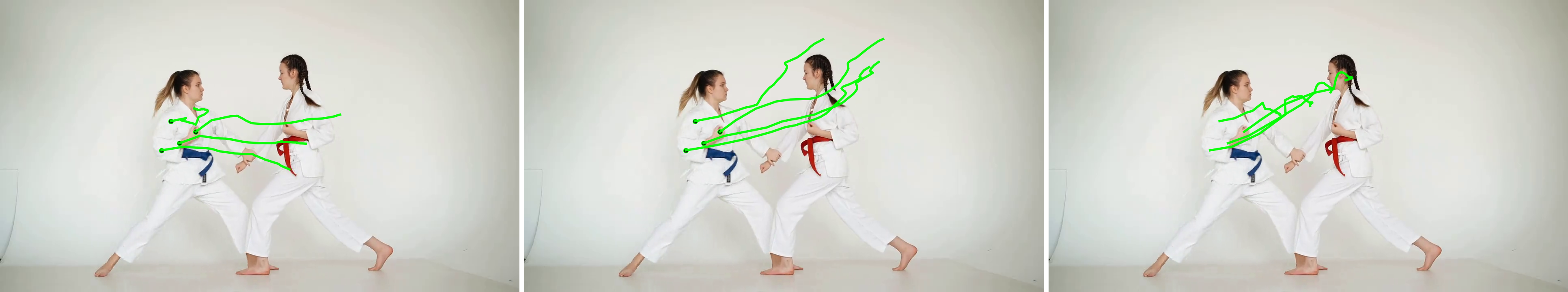}%
        }
    \end{tabular}

    \caption{
        Additional qualitative comparisons across seven representative
        forecasting sequences. The columns show Myriad$\dagger$, MPC, and ground truth, respectively.
        Compared with the matched Myriad$\dagger$ baseline, MPC generally
        produces trajectories that remain better aligned with moving objects
        and exhibit less drift toward nearby static regions.
    }
    \label{fig:app_seven_qualitative}
\end{figure}

\section{Additional Visualizations}

\noindent\textbf{Evolution of the learned motion prior.} Figure~\ref{fig:five_vertical} visualizes the learned motion prior over
multiple forecasting steps. Each example starts from the same initial
observation $I_0$, but the predicted prior changes over time as the available
point-motion state is updated. The learned maps are smoother and more
scene-aware than the sparse temporal-change targets: they concentrate around
the actor, object, or articulated region that drives the future motion, while
suppressing large static background areas.

Across the five examples, the response evolves with the underlying dynamics.
For human and hand-object scenes, the prior remains localized around the moving
body parts and manipulated objects. For animal and outdoor scenes, it tracks the
dominant moving region while preserving a coherent spatial support rather than
copying noisy frame-difference artifacts. These results illustrate the intended
role of MPC: the prior is not a fixed saliency map, but a step-adaptive estimate
of where motion evidence is currently relevant for trajectory forecasting.

\noindent\textbf{Query-point forecasting at different timesteps.}
Figure~\ref{fig:app_seven_qualitative} compares the matched low-data baseline
Myriad$\dagger$, MPC, and ground-truth trajectories across seven representative
sequences. The examples cover small object motion, outdoor human motion,
water-surface motion, hand-object interaction, night driving, indoor human
motion, and articulated body interaction.

The main visual pattern is that MPC trajectories remain more tightly attached
to the moving object or body part. In the mountain, water, desk, and night-driving
examples, MPC follows the active region more closely, whereas Myriad$\dagger$
shows larger drift or less coherent direction. In the indoor and human-motion
examples, MPC better preserves the relation between moving limbs and the nearby
object or person. These improvements are consistent with the motion-prior
conditioning mechanism: MPC does not change the trajectory output space, but it
uses location-dependent motion relevance to modulate the point representation
before each displacement prediction.

\section{Additional Discussions}

\begin{table}[tbp]
\centering
\small
\setlength{\tabcolsep}{4pt}
\begin{tabular}{lcc}
\toprule
{Setting} & {Prior AP} $\uparrow$ &
{Best-5} $\downarrow$ \\
\midrule
No prior & 0.1717 & 0.0501 \\
Original grayscale (\textbf{Ours}) & 0.2414 & 0.0396 \\
Flickering illumination & 0.2160 & 0.0364 \\
Shadows & 0.2380 & 0.0370 \\
Specular reflections & 0.2452 & 0.0372 \\
Compression artifacts & 0.2401 & 0.0376 \\
\midrule
Low camera motion & 0.2127 & 0.0379 \\
Medium camera motion & 0.1789 & 0.0364 \\
High camera motion & 0.1511 & 0.0383 \\
\bottomrule
\end{tabular}
\caption{Effect of appearance perturbations and camera motion on
motion-prior estimation and trajectory forecasting on OWM-95.}
\label{tab:prior_robustness}
\end{table}

\noindent\textbf{Robustness of motion-prior supervision.}
The motion-prior supervision target is constructed from grayscale
frame differences, which provide a dense measure of temporal
appearance change rather than direct physical motion labels.
Consequently, the target can also respond to illumination
variations, shadows, specular reflections, compression artifacts,
and camera motion. We investigate how these factors affect prior
estimation and downstream trajectory forecasting.
Table~\ref{tab:prior_robustness} reports the results under different
appearance perturbations and camera-motion levels on OWM-95.
Appearance corruptions generally reduce prior localization accuracy
compared with the original grayscale supervision. However, their
downstream Best-5 errors remain comparable to, or lower than, that
of the original setting. This indicates that the forecasting model
does not rely exclusively on precise localization by the auxiliary
prior estimator.
Camera motion has a more noticeable effect on prior estimation:
prior AP decreases from 0.2127 under low camera motion to 0.1511
under high camera motion. Nevertheless, the corresponding
forecasting errors remain relatively stable. These results suggest
that MPC can tolerate the tested levels of appearance and camera
perturbations, although substantial camera motion remains a
challenge for reliable prior estimation.

\begin{table}[tbp]
\centering
\small
\setlength{\tabcolsep}{4pt}
\begin{tabular}{lcc}
\toprule
{Setting} & {Prior AP} $\uparrow$ &
{Best-5} $\downarrow$ \\
\midrule
Original MPC & 0.2414 & 0.0396 \\
Perturbed point locations & 0.2393 & 0.0391 \\
Noisy displacements & 0.2425 & 0.0380 \\
Tracking failures and occlusions & 0.2476 & 0.0412 \\
\bottomrule
\end{tabular}
\caption{Robustness of MPC to perturbations in observed point
trajectories on OWM-95.}
\label{tab:tracking_noise}
\end{table}

\noindent\textbf{Robustness to tracking errors.} Since MPC estimates motion relevance from observed point trajectories,
errors in point locations and displacements may affect the estimated
prior and subsequent predictions. We evaluate this sensitivity by
perturbing point locations, adding noise to observed displacements,
and simulating tracking failures and occlusions.
As shown in Table~\ref{tab:tracking_noise}, moderate perturbations
to point locations and observed displacements result in comparable
forecasting performance. Simulated tracking failures and occlusions
cause a modest increase in Best-5 error, indicating that incomplete
or unreliable trajectory observations remain a potential source of
error. Nevertheless, the results suggest that MPC is reasonably robust to the tested tracking perturbations.

We further examine the relationship between tracking confidence
and forecasting error using TAPNext confidence scores. For each
video, we compute the mean raw tracking confidence over the
annotated forecast points within the 32-frame scoring window.
We then measure the Spearman correlation between this confidence
and Best-5 error. To assess performance under less reliable
tracking, both methods are evaluated on the same 32 videos with
the lowest mean confidence. Confidence intervals are estimated
using 5,000 video-level bootstrap resamples.
Table~\ref{tab:tracking_confidence} shows that both methods exhibit
a negative correlation between tracking confidence and forecasting
error. Thus, unreliable tracking remains challenging for both
approaches. Importantly, MPC achieves lower Best-5 error than
Myriad$\dagger$ on the same low-confidence subset, suggesting
that motion-prior conditioning retains its benefit under these
challenging tracking conditions.

\begin{table}[tbp]
\centering
\small
\setlength{\tabcolsep}{4pt}
\begin{tabular}{lcc}
\toprule
{Method} & {Spearman $\rho$}
& {Low-confidence Best-5} $\downarrow$ \\
\midrule
Myriad$\dagger$ & $-0.493$ & 0.0823 \\
MPC (Ours) & $-0.554$ & 0.0758 \\
\bottomrule
\end{tabular}
\caption{Relationship between tracking confidence and forecasting
error. Both methods are evaluated on the same 32 low-confidence
videos. The 95\% bootstrap confidence intervals for Spearman
correlation are $[-0.633,-0.324]$ for Myriad$\dagger$ and
$[-0.674,-0.399]$ for MPC.}
\label{tab:tracking_confidence}
\end{table}

\noindent\textbf{Extended cross-dataset ablation studies.} We further evaluate the individual conditioning designs across
OWM, PhysicsIQ, and Physion to examine whether their effects
generalize across different visual and physical environments.
Table~\ref{tab:cross_dataset_ablation} reports the Best-5 errors
for the extended ablation settings.
The results reveal dataset-dependent effects. On OWM, the full
MPC configuration achieves the lowest error among the evaluated
variants, supporting the benefit of combining visual context,
sparse motion, and point-specific spatial conditioning. On
PhysicsIQ, the global-prior variant performs better than the full
configuration, whereas on Physion, scalar gating and the
no-prior variant achieve lower errors. These differences indicate
that the optimal conditioning strategy depends on the underlying
scene dynamics and benchmark characteristics. Therefore, while
the full MPC framework provides consistent improvements over
the matched Myriad$\dagger$ baseline in the primary comparison,
the contribution of individual design choices is not uniform
across benchmarks.

\begin{table}[tbp]
\centering
\small
\setlength{\tabcolsep}{8pt}
\resizebox{\linewidth}{!}{\begin{tabular}{lccc}
\toprule
{Configuration} &
{OWM} $\downarrow$ &
{PhysicsIQ} $\downarrow$ &
{Physion} $\downarrow$ \\
\midrule
No prior & 0.0501 & 0.1142 & 0.0448 \\
Scalar gating & 0.0546 & 0.1335 & \textbf{0.0348} \\
Concatenation & 0.0485 & 0.1321 & 0.0638 \\
Visual-only conditioning & 0.0444 & 0.1388 & 0.0505 \\
Motion-only conditioning & 0.0433 & 0.1184 & 0.0558 \\
Static prior querying & 0.0513 & 0.1152 & 0.0764 \\
Global prior & 0.0422 & \textbf{0.0953} & 0.0476 \\
Full MPC & \textbf{0.0396} & 0.1049 & 0.0465 \\
\bottomrule
\end{tabular}}
\caption{Extended cross-dataset ablation results. Lower Best-5
trajectory error is better. Bold indicates the best result
within each benchmark.}
\label{tab:cross_dataset_ablation}
\end{table}

\noindent\textbf{Effect of training data scale.} We investigate how the amount of training data affects the
performance of MPC relative to the matched Myriad$\dagger$
baseline. Table~\ref{tab:data_scaling} reports the results using
different fractions of the training set.
MPC consistently achieves lower error on OWM across all
training-data scales. On PhysicsIQ and Physion, however, the
relative performance varies with the amount of training data.
In particular, the matched baseline performs better on some
intermediate-scale settings. These results suggest that the
benefit of motion-prior conditioning is not uniform across
benchmarks or data regimes, while demonstrating its effectiveness
on OWM even with limited training data.
%

\begin{table}[tbp]
\centering
\small
\setlength{\tabcolsep}{5pt}
\resizebox{\linewidth}{!}{\begin{tabular}{c|cc|cc|cc}
\toprule
Training & \multicolumn{2}{c|}{{OWM}} &
  \multicolumn{2}{c|}{{PhysicsIQ}} &
  \multicolumn{2}{c}{{Physion}} \\
data &
{MPC} & {Myriad$\dagger$} &
{MPC} & {Myriad$\dagger$} &
{MPC} & {Myriad$\dagger$} \\
\midrule
10\%  & 0.042 & 0.052 & 0.118 & 0.117 & 0.044 & 0.053 \\
25\%  & 0.038 & 0.048 & 0.117 & 0.117 & 0.047 & 0.058 \\
50\%  & 0.038 & 0.044 & 0.112 & 0.088 & 0.044 & 0.034 \\
100\% & 0.038 & 0.042 & 0.102 & 0.104 & 0.045 & 0.053 \\
\bottomrule
\end{tabular}}
\caption{Best-5 trajectory error under different training-data
scales. Lower is better.}
\label{tab:data_scaling}
\end{table}

\begin{table}[tbp]
\centering
\small
\setlength{\tabcolsep}{4.5pt}
\renewcommand{\arraystretch}{1.05}
\begin{tabular}{@{}llll@{}}
\toprule
Stage & Method & Accelerator & Requested resources \\
\midrule
Training
& Myriad$\dagger$
& NVIDIA V100
& 4 GPUs / 128\,GB RAM \\

Training
& MPC
& NVIDIA V100
& 4 GPUs / 128\,GB RAM \\

Evaluation
& Myriad$\dagger$
& NVIDIA V100
& 1 GPU / 64\,GB RAM \\

Evaluation
& MPC
& NVIDIA V100
& 1 GPU / 64\,GB RAM \\
\bottomrule
\end{tabular}
\caption{Computing resources for the controlled comparison. Myriad$\dagger$ and MPC use identical training and evaluation hardware,
ensuring that their measured differences are not caused by changes in the
computing environment.}
\label{app:computing_resources}
\end{table}

\begin{table*}[tbp]
\centering
\small
\setlength{\tabcolsep}{5.5pt}
\renewcommand{\arraystretch}{1.08}
\begin{tabular}{@{}lcccccc@{}}
\toprule
Method
& Train GPUs
& Train FLOPs/step
& Train mem./GPU
& Infer. FLOPs/iter.
& Infer. mem.
& Best-5 FLOPs \\
\midrule
Myriad$\dagger$
& $4\times$ V100
& $31.835$ T
& $9.944$ GiB
& $1.226$ T
& $2.750$ GiB
& $6.128$ T \\

MPC
& $4\times$ V100
& $32.360$ T
& $10.081$ GiB
& $1.783$ T
& $2.786$ GiB
& $8.915$ T \\

\midrule
Relative increase
& --
& $+1.65\%$
& $+1.38\%$
& $+45.47\%$
& $+1.31\%$
& $+45.47\%$ \\
\bottomrule
\end{tabular}

\caption{Computational cost under the controlled experimental setting. Both methods are trained on four NVIDIA V100 GPUs and evaluated on one
NVIDIA V100 GPU. Training FLOPs are reported per global optimization step
across four GPUs, whereas inference FLOPs and peak memory are measured for
one evaluation iteration on a single GPU. Best-5 FLOPs approximate five
independent stochastic predictions. Relative changes are computed with
respect to Myriad$\dagger$.}
\label{app:compute_profile}

\end{table*}

\section{Computing Resources}

\noindent\textbf{Hardware environment.}
All controlled comparisons between Myriad$\dagger$ and MPC use the same
V100-based training and evaluation protocol. As summarized in
Table~\ref{app:computing_resources}, both models are trained with four NVIDIA
V100 GPUs and evaluated on a single NVIDIA V100 GPU, with identical requested
CPU-memory budgets at each stage. This matched setting removes hardware
variation from the comparison, allowing the measured differences to be
attributed to the proposed motion-prior conditioning pathway.

The results reported for the original Myriad model and the video-generation baselines follow their respective H200-based evaluation protocols. Their throughput values are therefore not directly comparable to our measurements because runtime depends on the accelerator type, batch size, implementation, numerical precision, and sampling budget.

\noindent\textbf{Controlled computational comparison.}
Table~\ref{app:compute_profile} reports the computation and peak memory
measured from the selected checkpoints under the matched hardware protocol.
MPC increases the global training-step cost from $31.835$ to $32.360$ TFLOPs,
corresponding to only a $1.65\%$ increase over Myriad$\dagger$. Training peak
memory similarly rises by $1.38\%$, from $9.944$ to $10.081$ GiB per GPU.
These results show that motion-prior conditioning introduces little additional
cost during optimization.

The additional computation is more pronounced at inference. The cost of one
stochastic prediction increases from $1.226$ to $1.783$ TFLOPs, while the
corresponding Best-5 cost increases from $6.128$ to $8.915$ TFLOPs. In both
cases, the relative increase is $45.47\%$. In contrast, inference peak memory
increases by only $1.31\%$, from $2.750$ to $2.786$ GiB. The resulting profile
indicates that MPC primarily introduces additional arithmetic during
autoregressive prediction rather than substantially increasing activation
storage or model memory.

Under the same single-V100 implementation, throughput decreases from $155$ to
$147$ completed stochastic trajectory hypotheses per minute, a reduction of
approximately $5.2\%$. FLOPs and wall-clock throughput measure different
aspects of efficiency and need not vary proportionally, since the latter is
also affected by kernel utilization, memory access, batching, and implementation
overheads. We therefore report both quantities rather than using either as a
standalone efficiency measure.

\noindent\textbf{Parameter overhead.}
The computational increase does not result from a substantial expansion of
the forecasting backbone. As detailed in
Table~\ref{tab:app_parameter_overhead}, MPC preserves the
$664.92$M-parameter Myriad$\dagger$ backbone and introduces $9.84$M additional
parameters, yielding a total model size of $674.75$M. This corresponds to only
a $1.48\%$ increase over the matched backbone.

The two Vector FiLM branches account for most of the added capacity. The
visual- and motion-stream branches each contribute approximately $4.20$M
parameters, together representing $85.4\%$ of the MPC-specific increase.
These branches transform the queried prior response into feature-wise
modulation parameters for the visual and motion representations. By comparison,
the dense motion-prior estimator contributes only $1.45$M parameters, or
$14.7\%$ of the added capacity.

This decomposition highlights an important architectural property of MPC:
the method adds a lightweight spatial reasoning pathway around the existing
autoregressive forecaster rather than built a new prediction
backbone. The DINOv3 feature map is computed once from the initial frame and
reused throughout rollout, while the step-adaptive prior and dual-stream
modulation are updated as the predicted trajectory evolves. MPC therefore
trades a modest increase in model size and memory for additional
trajectory-conditioned computation at inference.

\begin{table}[tbp]
\centering
\small
\setlength{\tabcolsep}{4.5pt}
\renewcommand{\arraystretch}{1.05}
\begin{tabular}{@{}lrr@{}}
\toprule
Component & Parameters & Added-param. share \\
\midrule
Myriad$\dagger$ backbone
& $664.92$M
& -- \\

Motion-prior estimator
& $1.45$M
& $14.7\%$ \\

Visual-stream Vector FiLM
& $4.20$M
& $42.7\%$ \\

Motion-stream Vector FiLM
& $4.20$M
& $42.7\%$ \\

\midrule
Additional MPC parameters
& $9.84$M
& $100.0\%$ \\

MPC total
& $674.75$M
& $+1.48\%^{\ast}$ \\
\bottomrule
\end{tabular}

\vspace{2pt}
\begin{minipage}{0.98\linewidth}
\footnotesize
$^{\ast}$Relative increase over the Myriad$\dagger$ backbone; this value is
not an added-parameter share.
\end{minipage}
\caption{Parameter decomposition of MPC. Counts are obtained from the selected Myriad$\dagger$ and MPC checkpoints.
The added-parameter share measures each component's contribution to the total
MPC-specific increase of $9.84$M parameters. Individual component counts are
rounded, whereas the total is computed from the complete checkpoint counts.}
\label{tab:app_parameter_overhead}
\end{table}

\section{Limitations and Future Work}

\noindent\textbf{Temporal change is only a proxy for motion.}
MPC supervises the motion-prior estimator with dense grayscale frame
differences. This target is inexpensive and annotation-free, but it measures
appearance change rather than physical motion alone. It can therefore respond
to camera motion, illumination changes, shadows, specularities, compression
artifacts, or background flicker. Future work could replace or complement this
target with camera-compensated change maps, robust normalization, optical-flow
magnitude, or learned motion-segmentation targets while preserving low
annotation cost.

\noindent\textbf{Autoregressive rollout can accumulate errors.}
At inference, MPC rebuilds the spatial motion condition from recursively
predicted point locations and displacements, then re-estimates the motion prior
for the next step. This makes motion relevance adaptive to the evolving
trajectory state, but also exposes the model to compounding errors: an
incorrect displacement can affect both the next query location and the next
motion-prior estimate. Scheduled sampling, noisy-state training,
uncertainty-aware updates, or trajectory-set refinement could reduce this
exposure gap between teacher-forced training and autoregressive inference.

\noindent\textbf{Sparse point evidence gives incomplete spatial coverage.}
The motion condition is obtained by Gaussian splatting observed or predicted
point motion onto a feature grid. Regions far from valid tracks are therefore
weakly constrained by motion evidence and must rely more heavily on visual
context. This can be limiting when important moving objects receive few query
points or when interactions occur in poorly covered regions. Adaptive
query-point selection, uncertainty-guided point allocation, or learned spatial
propagation could improve coverage.

\noindent\textbf{Visual context is fixed to the initial frame.}
The DINOv3 feature map is extracted from the initial image and reused
throughout rollout. This is efficient and avoids using unavailable future
frames, but it cannot directly update appearance under deformation, occlusion,
newly revealed surfaces, or large viewpoint changes. A lightweight recurrent
visual memory or predicted latent scene update could provide richer evolving
context without requiring full-frame video generation.

\noindent\textbf{Motion relevance is not a full dynamics model.}
The learned prior indicates where motion-relevant evidence is likely to matter;
it does not directly prescribe the displacement direction, magnitude, or
interaction outcome. The rectified-flow head still has to model multimodal
future motion from the conditioned trajectory representation. As a result,
failures can occur in highly ambiguous, rare, or strongly interactive scenes.
Combining motion relevance with calibrated uncertainty, object-level structure,
or interaction priors is a promising direction for more reliable long-horizon
forecasting.

\section{Use of Generative AI Tools}
\label{app:llm_use}

Generative AI tools, including ChatGPT, were used solely as assistive
tools for language polishing, grammar correction, manuscript
organization, LaTeX formatting, caption refinement, code debugging, and figure layouts.
They were also used to help identify presentation inconsistencies in
mathematical notation, implementation descriptions, and supplementary
material organization.

The research ideas, problem formulation, methodological novelty, model
architecture, algorithmic design, implementation, experimental protocol,
and scientific interpretation were all developed, and validated
by the authors. All model components and training procedures were
implemented and tested by the authors. AI-generated code suggestions or
debugging recommendations were treated only as provisional assistance
and were manually inspected, modified where necessary, and verified
against the intended algorithm and actual program behavior.

Generative AI tools were not used to generate or alter training data,
point-trajectory annotations, benchmark labels, model predictions,
evaluation metrics, experiment logs, or reported numerical results.
They were not used to select favorable results, formulate scientific
claims without supporting evidence, or make autonomous research
decisions.

All AI-assisted text, code suggestions, mathematical expressions, and
visual drafts were manually reviewed, revised, and verified by the
authors. Bibliographic information was checked against the original
publications, while mathematical definitions, implementation details,
and numerical results were cross-checked against the source code,
configuration files, checkpoints, experiment logs, and evaluation
outputs. No generative AI system is listed as an author or treated as a
scientific source. The authors retain full responsibility for the
accuracy, originality, and integrity of the manuscript and supplementary
material.


\end{document}